\documentclass[10pt,twocolumn,letterpaper]{article}

\usepackage[applications,pagenumbers]{wacv}

\usepackage{dblfloatfix}
\usepackage{float}

\newcommand{\sname}{Instruct2Alert}
\newcommand{\lname}{executable instruction-to-alert workflow}
\newcommand{\llname}{\sname{}: Decoupling Visual Verification from Temporal Alert Control in Video Safety Monitoring}

\usepackage{fontawesome5}

\usepackage{array}
\usepackage[pass]{geometry}
\usepackage{microtype}
\AtBeginDocument{\microtypesetup{protrusion=false,expansion=false}}
\DeclareCaptionFont{inherit}{}
\DeclareCaptionLabelSeparator{stdcolon}{:\spacefactor2000\relax\space\space}

\AddToShipoutPicture*{%
  \AtPageUpperLeft{%
    \raisebox{-0.55in}{\makebox[\paperwidth]{\parbox[b]{0.9\paperwidth}{\centering\scriptsize
      \copyright~2027 IEEE. Personal use of this material is permitted. Permission from IEEE must be
      obtained for all other uses, in any current or future media, including reprinting/republishing
      this material for advertising or promotional purposes, creating new collective works, for resale
      or redistribution to servers or lists, or reuse of any copyrighted component of this work in
      other works.}}}}}

\definecolor{wacvblue}{rgb}{0.21,0.49,0.74}
\usepackage[pagebackref,breaklinks,colorlinks,allcolors=wacvblue]{hyperref}

\def\wacvPaperID{1111}
\def\confName{WACV}
\def\confYear{2027}

\title{\llname}

\author{
Yoel Shin$^{1}$ \qquad Byung-In Kim$^{1}$ \qquad Sangwoo Mo$^{1}$\thanks{Corresponding author.}\\
$^{1}$Pohang University of Science and Technology (POSTECH), Republic of Korea\\
{\tt\small \{yoelshin, bkim, sangwoo.mo\}@postech.ac.kr}
}

\begin{document}
\maketitle

\begin{abstract}
Video safety monitoring requirements are often expressed as natural-language scenario queries that cannot be verified from individual frames. Such queries entangle target entities, spatial relations, frame-observable conditions, and duration constraints. Frame-level vision-language model (VLM) responses, by contrast, provide only local and unstable evidence. We find that resolving the visual side of this entanglement worsens the temporal side. A planned frame-verifiable prompt improves coverage, but it also sharply increases spurious intervals. Intermittent negative responses within genuine events fragment the alerts that do fire. Better prompting alone therefore cannot produce reliable alerts. We propose Instruct2Alert, an executable instruction-to-alert workflow that decouples these concerns. A planner compiles each query into a specification of targets, frame-verifiable predicates, grounding modules, and temporal parameters. A grounded verifier executes only the specification's visual portion. A temporal controller then applies the instruction-derived activation threshold and a fixed clearing tolerance to form alert intervals. The workflow requires no task-specific VLM training. We evaluate on a new 100-scenario interval-level benchmark from 85 videos. On this benchmark, planned prompting alone raises segment recall from 0.745 to 0.940 but nearly doubles false-alert episodes, from 125.7 to 221.3. The complete workflow holds segment recall at 0.934 while reducing false-alert episodes to 66.3, at the cost of longer detection delay.\footnote{\faGithub\ \href{https://github.com/yoelshin-postech/Instruct2Alert}{\texttt{github.com/yoelshin-postech/Instruct2Alert}}}
\end{abstract}

\begin{figure*}[!t]
    \centering
    \includegraphics[width=0.98\textwidth]{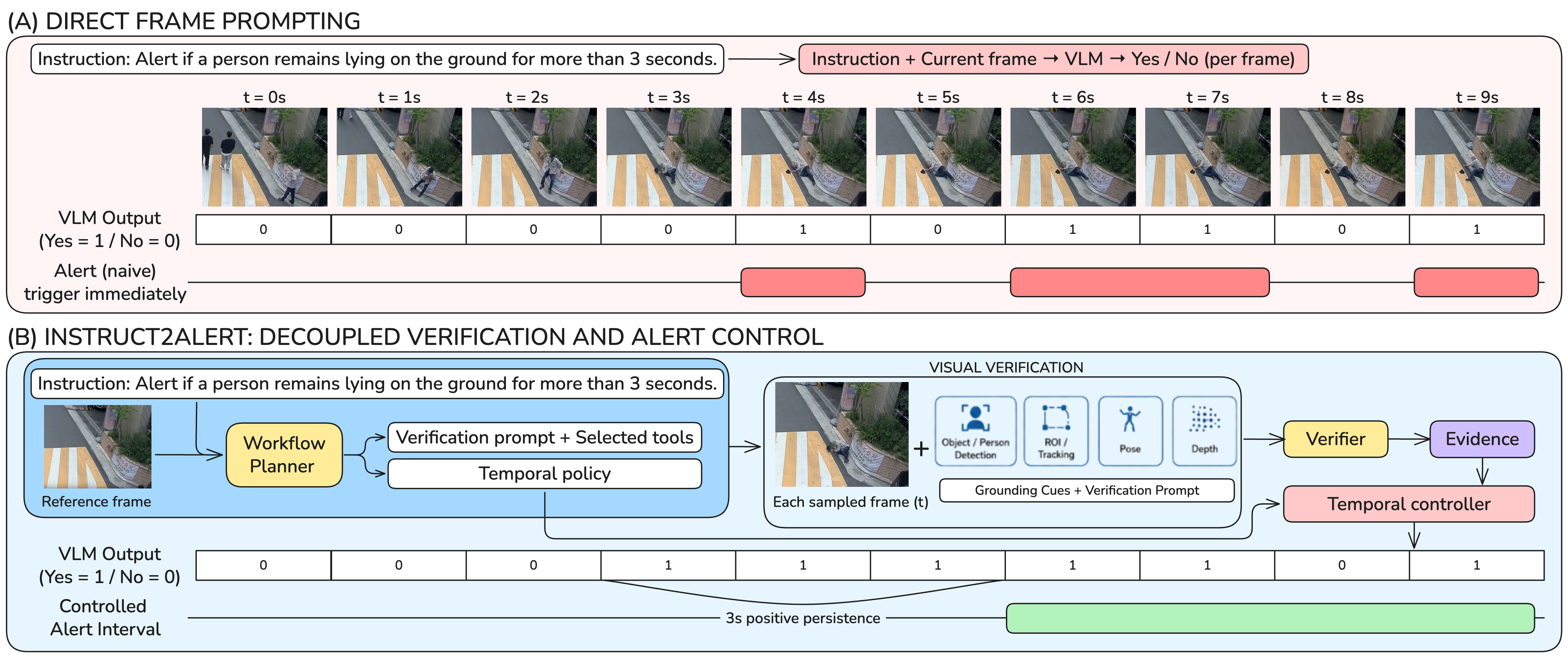}
    \caption{
    \textbf{Overview of \sname{}.}
    (A) Direct frame prompting bypasses explicit workflow planning and
    entangles visual verification with alert timing, producing fragmented
    alerts from unstable responses.
    (B) The planner generates a frame-verifiable prompt, grounding modules,
    and a temporal policy. The verifier produces binary evidence, and
    the temporal controller converts it into a stable alert interval.
    The isolated negative at $t=8$\,s is suppressed by the fixed clearing
    tolerance $\tau_{\mathrm{off}}=1$\,s.
    }
    \label{fig:method_overview}
\end{figure*}

\section{Introduction}
\label{sec:intro}

Safety monitoring relies on continuous video streams and natural-language instructions describing hazardous or policy-violating situations. We call such a requirement an \emph{instruction} and its instantiation on one video a \emph{scenario query}. Recent video-language models and safety-oriented systems monitor conditions beyond fixed visual classes \cite{maaz2024videochatgpt,lin2024videollava,abdullah2025isafetybench,wu2025monitorvlm}, yet exhibit single-frame bias and temporal inconsistency \cite{lei2023revealing,jung2025consistency}, while such instructions jointly specify entities, relations, visual conditions, and duration constraints. ``Alert if a person remains on the ground for more than five seconds'' combines a frame-verifiable posture condition with a temporal requirement that no single image can settle. Prompting with the query as written asks one response to settle both at once, and the resulting instability reaches the operator as alerts to be read and dismissed. Repairing the visual side alone does not help. A planned frame-verifiable prompt makes the verifier answer positively more often, which raises coverage but also multiplies spurious intervals, while scattered negatives inside genuine events fragment the alerts that do fire. Coverage and reliability therefore move in opposite directions (Sec.~\ref{sec:main_results}), and reliable alerts require the temporal decision to leave the verifier.

Instruction-driven monitoring thus imposes two requirements at once: the condition is authored at deployment time rather than drawn from a vocabulary fixed in advance, and the judgment of when it has held long enough sits outside the model that reads the frame. Existing work meets one at a time, as discussed in Sec.~\ref{sec:related_work}.

Fig.~\ref{fig:method_overview} contrasts the two designs. Direct frame prompting (A) entangles the visual condition and the alert decision in a single response, whereas \textbf{\sname{}} (B), our \lname{}, meets both requirements by assigning them to separate stages. A workflow planner first compiles each instruction into an executable specification of targets, frame-verifiable conditions, grounding configurations, and temporal parameters. From that specification the verifier answers only the \emph{verification prompt} on each sampled frame, using the grounding cues the configuration produces, so it is never given the means to reason about elapsed time. A temporal controller then turns the resulting binary evidence into alert intervals under the instruction-derived activation threshold and a fixed clearing tolerance. We address instructions with one target, one frame-verifiable predicate, and at most one duration threshold, excluding nested Boolean and multi-duration~clauses.

Our contributions are threefold. First, we identify a tension specific to instruction-driven monitoring: repairing the visual side of an instruction worsens the temporal side, so coverage and false alerts rise together under better prompting (segment recall 0.745 to 0.940, false-alert episodes 125.7 to 221.3). Second, we address this tension with a workflow that reads the duration clause out of the instruction and hands it to an external controller as an activation threshold, so the verifier is never asked about elapsed time. The asymmetric activation and clearing that controller applies is itself standard. What the workflow supplies is the threshold, derived per query rather than tuned per deployment. Third, we construct a 100-scenario interval-level benchmark over 85 videos that isolates the false-alert burden an operator would face. It exposes what timestamp scores hide: F1 rises by only 0.036 while false-alert episodes fall by 65.8\%, so \mbox{timestamp-level metrics understate interval-level reliability}.

\section{Related Work}
\label{sec:related_work}

\begin{table*}[!b]
    \centering
    \small
    \setlength{\tabcolsep}{6pt}
    \renewcommand{\arraystretch}{1.08}
    \caption{\textbf{Planned workflow for one instruction.} The planner splits
    the instruction into a frame-level condition, answered by the verifier, and
    a duration, held by the temporal controller as an activation threshold.}
    \label{tab:workflow_schema_example}
    \begin{tabular}{
    p{0.18\textwidth}
    p{0.29\textwidth}
    p{0.45\textwidth}}
    \hline
    Workflow component & Generator output & Downstream use \\
    \hline

    Targets
    &
    \begin{tabular}[t]{@{}l@{}}
    \texttt{targets.main}: \texttt{person}\\
    \texttt{targets.other\_targets}: \texttt{[]}
    \end{tabular}
    &
    Guides person detection and ROI extraction.
    \\
    \hline

    Target binding
    &
    \texttt{target\_pair}: \texttt{[main, null]}
    &
    Binds the rule to the main target.
    \\
    \hline

    Frame-level condition
    &
    \texttt{condition}: \texttt{lying\_on\_ground}
    &
    Defines the visual condition without temporal alert logic.
    \\
    \hline

    Verification prompt
    &
    \begin{tabular}[t]{@{}l@{}}
    \texttt{verification\_prompt.query}:\\
    ``Is a person lying on the ground?''
    \end{tabular}
    &
    Queried by the VLM and parsed into binary evidence.
    \\
    \hline

    Grounding configuration
    &
    \begin{tabular}[t]{@{}l@{}}
    \texttt{additional\_modules}: [\texttt{Pose}]\\
    \texttt{od\_hit\_supplement}:\\
    ``Look for a horizontal body orientation\\
    with torso and legs at ground level.''
    \end{tabular}
    &
    \begin{tabular}[t]{@{}l@{}}
    Provides full-frame, ROI, and keypoint cues.
    \end{tabular}
    \\
    \hline

    Duration parameter
    &
    \texttt{parameters.duration\_sec}: 5
    &
    Activates after five seconds of consecutive positive evidence.
    \\
    \hline

    \end{tabular}
\end{table*}

We organize prior work along the two requirements of Sec.~\ref{sec:intro}: where the monitored condition comes from, and where the temporal judgment lives.

\noindent\textbf{Video-based safety monitoring.} Video anomaly detection (VAD) scores frames or clips \cite{sultani2018real}, while occupational safety systems map visual evidence to predefined requirements through semantic rules, grounded queries, or violation detectors \cite{fang2023semantic,liu2022unsafe,onal2025unsafenet,chharia2025safeconstruct}. Both define the watched behaviors before deployment, so the condition is a design-time choice, not one an operator~writes.

\noindent\textbf{VLMs for safety monitoring.} Open-ended language-visual alignment loosens that constraint. Video-language models extend image-language reasoning to question answering, captioning, dialogue, and instruction following \cite{maaz2024videochatgpt,zhang2023videollama,lin2024videollava,wang2024internvideo2}, and recent systems handle long or streaming video through memory, token compression, and online inference \cite{song2024moviechat,qian2024streaming,chen2024videollmonline,ding2025streammind}. Building on this, language-guided VAD performs anomaly recognition, localization, and explanation \cite{wu2024vadclip,zanella2024harnessing}, occupational-safety VLMs address workplace compliance and domain-specific knowledge \cite{chen2025clip2safety,chan2025ontology,abidi2026safevision}, iSafetyBench and SteelBench evaluate industrial safety understanding \cite{abdullah2025isafetybench,yarrabothula2026steelbench}, and MonitorVLM detects mining violations from regulations \cite{wu2025monitorvlm}. Their differing protocols make them task-compatibility references rather than controlled comparisons (Sec.~\ref{sec:external}), and each response settles what a frame or clip shows without carrying alert state forward, so the temporal judgment stays inside the model that reads the~pixels.

\noindent\textbf{Structured and temporal video reasoning.} A separate line moves that judgment outside. Visual programming and ProViQ decompose a query into executable calls to pretrained modules \cite{gupta2023visual,suris2023vipergpt,choudhury2024proviq}, but return a one-time answer rather than maintain alert state over a stream. Temporal action localization, online action detection, and video-language grounding \cite{zhang2022actionformer,wang2021oadtr,wang2023memory,lin2023univtg} track boundaries explicitly, yet only over a fixed vocabulary or an already-observed clip. Earlier surveillance rule systems \cite{ohara2010versa,yadav2019vidcep} face the same limit, since their spatiotemporal rules are hand-authored per deployment. Closest in spirit, natural-language requirements translate into temporal logic \cite{chen2023nl2tl}, yet yield a formula rather than a specification binding a visual predicate to a grounding configuration. External temporal state thus costs a condition fixed in~advance.

\noindent\textbf{Instruction-conditioned monitoring.} Closest to our setting, MoniTor conditions online VAD on natural-language instructions \cite{yang2025monitor}, with the model itself judging when a stream warrants attention. Its instructions steer scoring within the anomaly vocabulary of UCF-Crime and XD-Violence rather than naming the condition to be watched, and its evaluation path is packaged around those two benchmarks, with no entry point for a constraint authored at deployment time. Neither requirement is therefore met together: methods admitting open-ended conditions keep temporal judgment in the model, and methods externalizing it fix the condition in advance. \sname{} compiles the instruction into an executable specification binding a frame-verifiable predicate, a grounding configuration, and a duration clause that becomes an activation threshold, so the verifier answers only single-frame questions while alert state resides in an external controller, a path from instruction to alert intervals that no prior method provides. Its contribution is not a new planning model, perception module, or temporal operator, but the instruction-conditioned~pipeline that connects them.

\section{\sname{}}
\label{sec:framework}

\subsection{Overview}
\label{sec:overview}

\setcounter{figure}{2}
\begin{figure*}[!b]
    \centering
    \includegraphics[width=\textwidth]{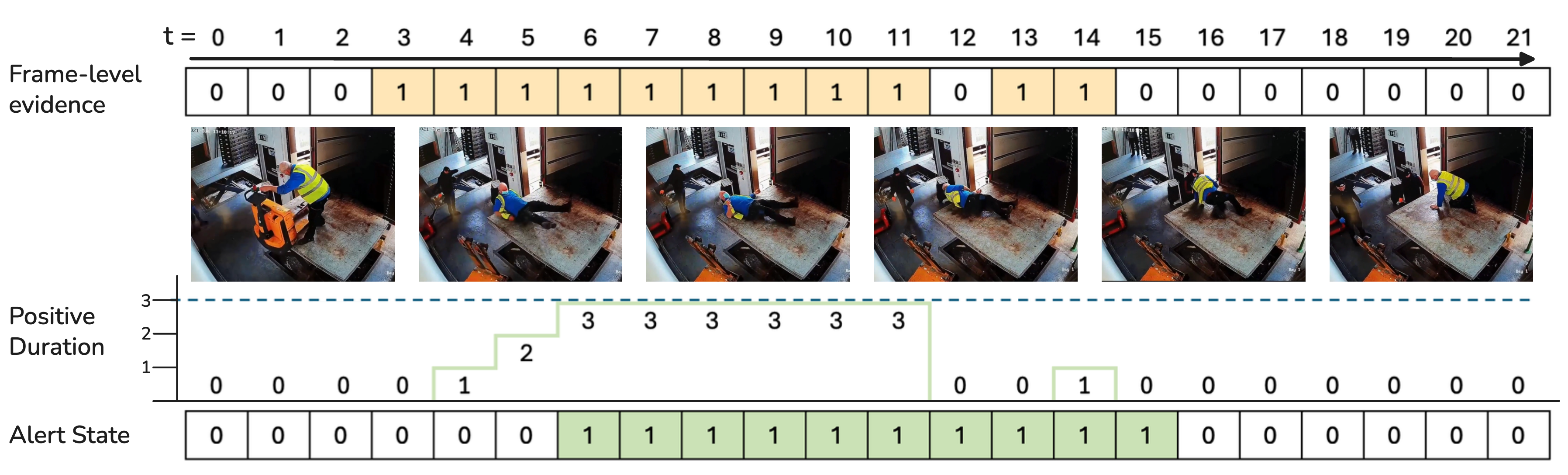}
    \caption{
    \textbf{Duration-aware alert generation.}
    Alert state for
    ``Alert if a person remains lying on the ground for more than 3 seconds,''
    with $\tau_{\mathrm{on}}=3$\,s and $\tau_{\mathrm{off}}=1$\,s.
    Positive evidence from $t=3$\,s activates the alert at $t=6$\,s upon
    reaching the activation threshold. The isolated negative at $t=12$\,s is
    suppressed by the clearing tolerance, while continuous negative evidence
    from $t=15$\,s clears the alert at $t=16$\,s.
    }
    \label{fig:duration_alert_generation}
\end{figure*}

Given a video stream $V = \{(I_t, u_t)\}_{t=1}^{T}$, a query $q$, and a reference frame $I_\text{ref}$, \sname{} produces alert intervals $\mathcal{A} = \{[s_i, e_i]\}_{i=1}^{N}$, as illustrated in Fig.~\ref{fig:method_overview}b. The workflow planner constructs a workflow $W = G(q, I_\text{ref})$ once per query, the verifier evaluates it per sampled frame, and the temporal controller maps the resulting evidence to $\mathcal{A}$. This follows the two requirements of Sec.~\ref{sec:intro}: the planner compiles whatever condition the instruction names, and the controller holds the duration, so no single response decides both what a frame shows and how long it has held. Within that scope, supported predicates cover presence or absence, object or person states, qualitative spatial relations, and coarse count or negation conditions in one verification prompt. Rules maintain independent temporal states and use any-positive pooling, so each video--query pair alerts on its own, without guaranteeing the same physical instance across observations or state shared across cameras. Planner outputs are validated only for parseable JSON, so a semantically incorrect workflow propagates uncorrected.

\subsection{Workflow Planning}
\label{sec:workflow_generation}

Each rule $r$ in $W$ binds a target $b_r$, a frame-verifiable condition $c_r$, a verifier configuration $v_r$, and a temporal policy $\pi_r$. Execution yields $y_t=v_r(I_t,b_r,c_r)$, while $\pi_r$ maps $\{(y_t,u_t)\}_{t=1}^{T}$ to maximal active intervals. The planner sees one frame because instructions refer to the scene they are authored for: a zone on one side of the view or one doorway among several cannot be bound from text alone. Duration wording in $q$ is extracted into $\tau_{\mathrm{on}}$ and removed from the verification prompt, so $v_r$ is never given the means to reason about elapsed time. This separation is enforced when the prompt is written, not left to convention. Table~\ref{tab:workflow_schema_example} traces it through one instruction, field by field: ``remains down on the ground for more than five seconds'' yields the single-frame verification prompt ``Is a person lying on the ground?'' together with $\tau_{\mathrm{on}}=5$, and the verifier sees only the former. A condition that cannot be reduced to such a prompt lies outside the supported rule form. Fig.~\ref{fig:planner_example} illustrates planning. The evaluated instruction families cover human posture and state, restricted-area interaction, proximity and loitering, vehicle and traffic behavior, object or structural hazards, and compliance, count, or absence. They constrain the planner's target, condition, grounding, and duration choices. The supplementary material lists the grounding cues available to each family.

\setcounter{figure}{1}
\begin{figure}[!t]
    \centering
    \includegraphics[width=\linewidth]{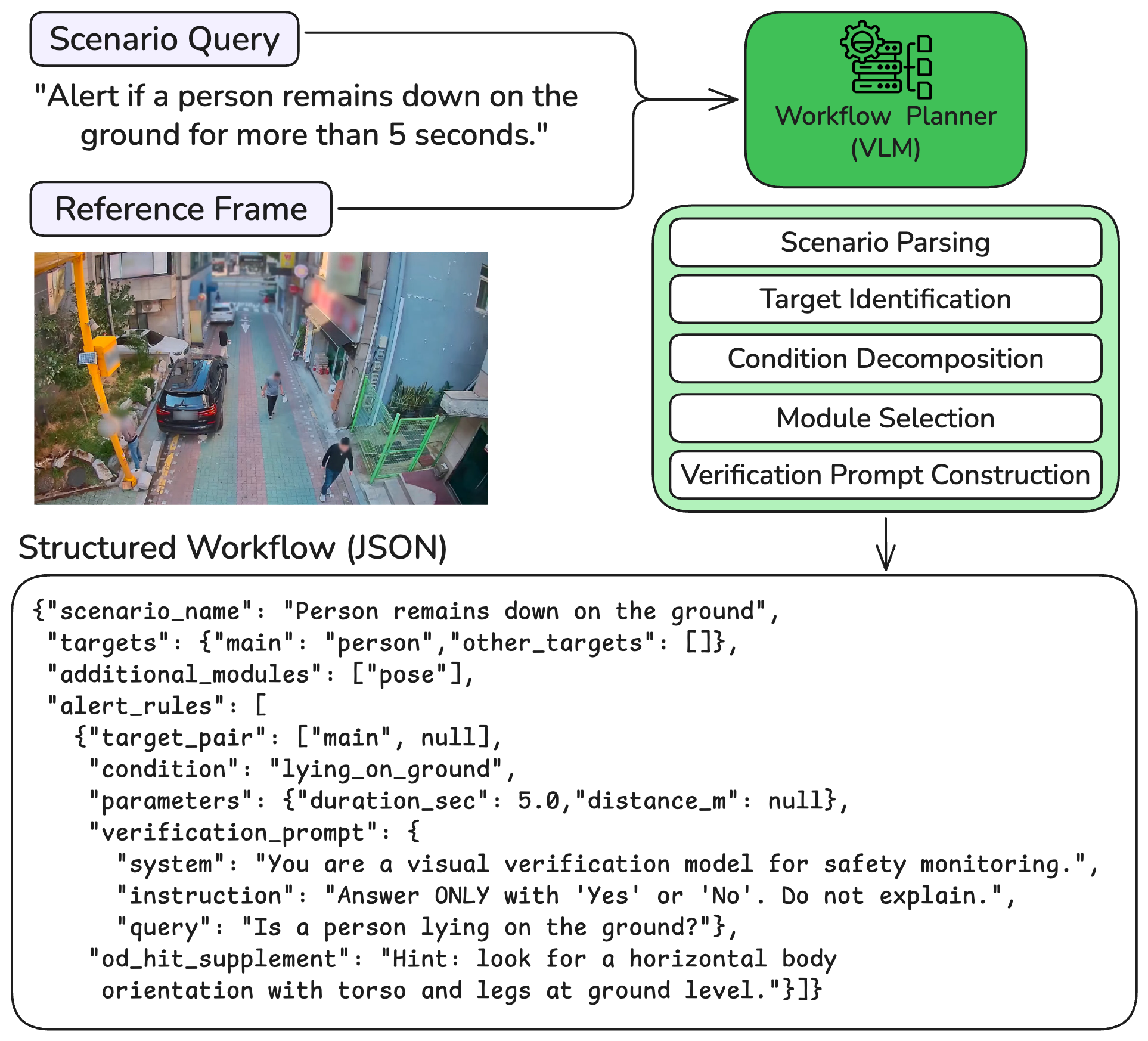}
    \caption{%
    \textbf{Representative workflow planning.}
    For a duration-conditioned lying scenario, the planner identifies the
    target, selects scenario-relevant grounding cues, constructs a
    frame-verifiable prompt, and extracts the duration~parameter.
    }
    \label{fig:planner_example}
\end{figure}
\setcounter{figure}{3}

\subsection{Grounded Visual Verification}
\label{sec:verification}

Selected detectors and optional pose or depth modules process each sampled frame, and tracking associates targets across observations \cite{jocher2024yolo11,zhao2024realtime,yang2024depth,kalman1960new}. The verifier receives the full frame, target regions of interest (ROIs), and, when applicable, the \texttt{od\_hit\_supplement}, a planner-generated grounding hint describing scenario-relevant evidence. Pose and relative-depth outputs are converted into textual body-configuration and spatial cues that support, but do not independently determine the rule outcome. The reference frame is used only during planning and is not supplied as an appearance template at execution time. The full frame is provided, and unavailable or inapplicable ROI grounding follows the full-frame path rather than being treated as negative evidence, so a detector miss cannot manufacture a negative. A deterministic parser converts verifier responses into binary evidence without manual correction and forwards $\{(y_t,u_t)\}$ to the controller in Sec.~\ref{sec:alert_generation}. The prompt template, decoding settings, and parsing rule that fix this contract are listed in the supplementary~material.

\subsection{Temporal Alert Control}
\label{sec:alert_generation}

Binary frame-level evidence cannot always serve directly as the alert state. A scenario may require positive evidence to persist for a specified duration, while isolated negative responses may fragment an active alert. For duration-conditioned rules, the controller therefore applies asymmetric activation and clearing, as illustrated in Fig.~\ref{fig:duration_alert_generation}. The query-derived threshold $\tau_{\mathrm{on}}$ controls activation, whereas the fixed tolerance $\tau_{\mathrm{off}}$ suppresses brief negative interruptions after activation. Let $y_t\in\{0,1\}$ denote frame-level evidence observed at timestamp $u_t$, and let $a_t\in\{0,1\}$ denote the alert state held from $u_t$ until the next observation. With $\Delta_t=u_t-u_{t-1}$, the elapsed duration of the current positive evidence run is
\begin{align*}
d_t^+ &=
\begin{cases}
d_{t-1}^+ + \Delta_t, & y_t=1 \land y_{t-1}=1,\\
0, & \text{otherwise},
\end{cases}\\[2pt]
a_t &=
\begin{cases}
1, & a_{t-1}=0 \land y_t=1 \land d_t^+\geq\tau_{\mathrm{on}},\\
0, & a_{t-1}=1 \land y_t=0 \land d_t^-\geq\tau_{\mathrm{off}},\\
a_{t-1}, & \text{otherwise},
\end{cases}
\end{align*}
with $d_t^-$ defined symmetrically for $y_t=0$, and $d_1^+=d_1^-=a_1=0$, so the first observation of each run has zero elapsed duration. For wording such as ``more than $N$ seconds,'' the executor sets $\tau_{\mathrm{on}}=N$ and activates at the first observation satisfying $d_t^+\geq\tau_{\mathrm{on}}$. For rules without an explicit duration condition, $\tau_{\mathrm{on}}=0$ and $a_t=y_t$, yielding immediate activation and clearing, and $\tau_{\mathrm{off}}$ is not applied. The tolerance is one-sided by construction. Once an alert is active, negative runs shorter than $\tau_{\mathrm{off}}$ leave it standing. Before activation, though, a single negative observation resets $d_t^+$ to zero, so intermittent evidence can delay activation well beyond $\tau_{\mathrm{on}}$. This favors interval stability over detection speed, as detailed in Sec.~\ref{sec:stratified}. $\tau_{\mathrm{on}}$ is query-derived, whereas all main experiments use the fixed default $\tau_{\mathrm{off}}=1$\,s. This default is neither query-derived nor tuned on validation performance (Sec.~\ref{sec:temporal_controls}), and any $\tau_{\mathrm{off}}$ from 0.5 to 5\,s keeps F1 within 0.702--0.712 (supplementary material). The recurrences above apply only when $\Delta_t\leq2.0$\,s. For larger gaps, both run timers are reset before processing $y_t$, so the unobserved interval contributes to neither positive nor negative continuity while the current alert state is preserved. This threshold was also fixed before evaluation and never triggers, as the largest observed gap is 1.60\,s. The final set $\mathcal{A}$ contains the maximal intervals for which~$a_t=1$.

\section{Experiments}
\label{sec:experiments}

\subsection{Setup}
\label{sec:setup}

\noindent\textbf{Benchmark.}
We evaluate \sname{} on a 100-scenario interval-level benchmark from 85 videos drawn from UCF-Crime~\cite{sultani2018real} (28 scenarios), AI-Hub CCTV datasets~\cite{aihub171,aihub71850,aihub71953} (26), public YouTube footage (17), iSafetyBench~\cite{abdullah2025isafetybench} (13), NWPU Campus~\cite{cao2023nwpu} (9), and WEDA-FALL~\cite{marques2023wedafall} (7). The 100 scenarios divide evenly into 50 Event and 50 State cases spanning industrial, public-space, and traffic footage, with each video--query pair carrying at least one positive interval and inactive portions providing negative exposure. Mean scenario duration is 67.6\,s, and the 50 duration-conditioned scenarios have a mean parsed threshold of 6.1\,s. Ground-truth intervals begin when the queried condition becomes observable and end when it ceases, with onset shifted to the first timestamp reaching the parsed threshold so a system activating exactly on time incurs no delay. No clearing tolerance is applied to ground truth, keeping the controller's asymmetry out of the annotation. All queries and intervals were produced by one author under a fixed protocol. Independent relabeling of all 100 scenarios reached mean temporal IoU 0.853, with 96 above 0.5 and 97 above the 0.3 matching threshold. Mean onset and offset deviations were 0.76\,s and 0.84\,s.

\noindent\textbf{Metrics.}
We report timestamp-level and interval-level metrics, since timestamp scores alone hide the alert burden an operator sees. Precision, Recall, F1, and Accuracy are computed from sampled alert states and macro-averaged over scenarios, as is Macro FPR over negative timestamps. At the interval level, False Alert Episodes (FA Ep.) counts wholly spurious predicted intervals, Segment Recall (SegRec) the fraction of ground-truth intervals some prediction touches, and TTD P90 the 90th-percentile time-to-detect over detected intervals, macro-averaged with zero for scenarios that detect nothing. Because SegRec credits a ground-truth interval whenever any prediction shares one timestamp with it, we also report $\mathrm{R@tIoU}_{0.3}$, requiring one-to-one matching at temporal IoU 0.3. For scenario $m$, $G_m$ and $P_m$ denote ground-truth and predicted intervals, $p\bowtie g$ overlap at a sampled timestamp, and $q(p,g)=|p\cap g|/|p\cup g|$. With $\mathcal{M}^{0.3}_m$ a maximum-cardinality one-to-one matching among pairs satisfying
$q(p,g)\geq0.3$,
\[
\begin{gathered}
\mathrm{FAEp}
=
\sum_m\sum_{p\in P_m}
\mathbf{1}\!\left[\nexists g\in G_m:\,p\bowtie g\right],\\[3pt]
\mathrm{SegRec}
=
\frac{
\sum_m\sum_{g\in G_m}
\mathbf{1}\!\left[\exists p\in P_m:\,p\bowtie g\right]
}{
\sum_m |G_m|
},\\[3pt]
\mathrm{TTD}(g)
=
\min_{\substack{t:\,u_{m,t}\in g\\a_{m,t}=1}}
\left(u_{m,t}-s(g)\right),\\[3pt]
\mathrm{R@tIoU}_{0.3}
=
\frac{\sum_m|\mathcal{M}^{0.3}_m|}
{\sum_m |G_m|}.
\end{gathered}
\]

\begin{table*}[!b]
    \centering
    \caption{
    \textbf{Staged component analysis.}
    Each row adds one stage to Direct Prompt, sharing the backbone, frames,
    timestamps, and evaluator. Planned prompts and grounding raise coverage and
    false alerts together. Only the temporal stage improves~both.
    }
    \label{tab:ablation}
    \footnotesize
    \setlength{\tabcolsep}{4.0pt}
    \renewcommand{\arraystretch}{1.15}
    \begin{tabular*}{\textwidth}{
    @{\extracolsep{\fill}}
    lccccccccc
    @{}
    }
    \hline
    Method
    & P
    & R
    & F1
    & Acc
    & FA Ep. $\downarrow$
    & Macro FPR $\downarrow$
    & SegRec $\uparrow$
    & R@tIoU$_{0.3}$ $\uparrow$
    & TTD P90 (s) $\downarrow$ \\
    \hline
    Direct Prompt
    & $0.558$
    & $0.503$
    & $0.462$
    & $0.774$
    & $125.7$
    & $0.116$
    & $0.745$
    & $0.462$
    & $1.834$ \\
    Workflow Verify
    & $0.619$
    & $\mathbf{0.818}$
    & $0.652$
    & $0.791$
    & $221.3$
    & $0.278$
    & $0.940$
    & $0.736$
    & $\mathbf{0.333}$ \\
    Workflow + Onset
    & $0.665$
    & $0.734$
    & $0.636$
    & $0.832$
    & $103.0$
    & $0.147$
    & $0.881$
    & $0.682$
    & $1.447$ \\
    Grounded Verify
    & $0.670$
    & $0.799$
    & $0.676$
    & $0.810$
    & $194.0$
    & $0.225$
    & $\mathbf{0.959}$
    & $0.739$
    & $0.435$ \\
    \sname{} (Full)
    & $\mathbf{0.758}$
    & $0.775$
    & $\mathbf{0.712}$
    & $\mathbf{0.867}$
    & $\mathbf{66.3}$
    & $\mathbf{0.102}$
    & $0.934$
    & $\mathbf{0.764}$
    & $2.395$ \\
    \hline
    \end{tabular*}
\end{table*}

\begin{figure*}[!b]
    \centering
    \includegraphics[width=\textwidth]{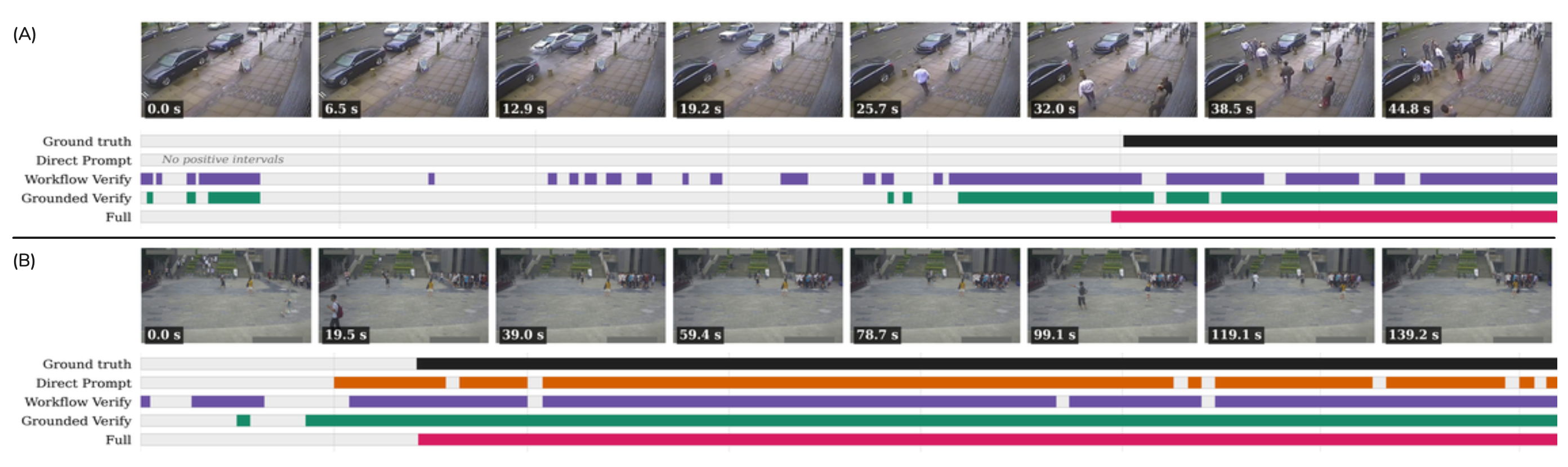}
    \caption{
    \textbf{Stage-wise qualitative comparison.}
    Eight sampled frames with ground truth and predictions from Direct Prompt,
    Workflow Verify, Grounded Verify, and Full, seed 2027. Colored bars denote
    positive intervals, gray regions inactive states.
    (A) ``Alert if a person remains on the road for more than 5 seconds''
    never activates directly. The planner's ``Is a person present on the
    road?'' instead yields an aligned alert.
    (B) ``Alert if at least 20 people gather below the stairs and remain there
    for more than 10 seconds'' becomes ``Are at least twenty people present
    below the stairs?'', consolidating predictions into a single
    Full~interval.
    }
    \label{fig:qualitative_examples}
\end{figure*}

\medskip
\noindent\textbf{Variants.}
\emph{Direct Prompt} applies the query to sampled frames and treats each response as an immediate alert. Since no prior method takes an instruction directly to alert intervals, \emph{Direct Prompt} serves as the closest controlled reference, as discussed in Sec.~\ref{sec:related_work}. It shares the same backbone, frames, and evaluator as the staged variants that isolate what each stage adds. \emph{Workflow Verify} substitutes the planner-generated frame-verifiable prompt. \emph{Workflow + Onset} adds instruction-derived activation but clears immediately on negative evidence. \emph{Grounded Verify} adds workflow-selected grounding cues without interval control. \emph{\sname{} (Full)} combines all three stages. Adapted external methods are reported separately in Sec.~\ref{sec:external}.

\medskip
\noindent\textbf{Implementation.}
Main configurations use three trials, reported as means. Paired comparisons use 95\% CIs from bootstrapping the 85 video clusters, since scenarios from one video are not independent. Aligned comparisons reuse frame indices and timestamps from the corresponding Qwen-based runs. For each backbone, the planner and verifier are separate instances of the same VLM. The main experiments use Qwen3-VL-8B~\cite{bai2025qwen3vl}, with LLaVA-OneVision-1.5-8B~\cite{an2025llavaonevision15}, InternVL3-8B~\cite{zhu2025internvl3}, and MiniCPM-V-4.5~\cite{yu2025minicpmv45} substituted end to end. Perception modules and low-temperature decoding with short output caps stay the same across backbones. Experiments use two NVIDIA RTX 4500 Ada GPUs with 24\,GB each, one for the verifier and one for the remaining modules. Frames are skipped by wall-clock latency, with reads capped at 10\,Hz. Across three trials the realized cadence is $1.97\pm1.24$\,Hz with median 1.24\,Hz. Sample standard deviations, full configurations, and diagnostics are in the supplementary~material.

\subsection{Main Results}
\label{sec:main_results}
Relative to Direct Prompt, \sname{} raises SegRec and $\mathrm{R@tIoU}_{0.3}$ while cutting FA Ep.\ by nearly half, with an F1 gain of $+0.250$ (95\% CI $[0.175,0.321]$) under paired bootstrap over the 85 source-video clusters, at the cost of detection delay, as shown in Table~\ref{tab:ablation}. Every variant shares the backbone, frames, timestamps, and evaluator with Direct Prompt, so each row adds one stage: Workflow Verify and Grounded Verify repair the visual side of the decoupling, whereas Workflow + Onset and \sname{} act on alert timing. These variants characterize stages, not effects. Repairing the visual side alone makes alerts worse. A planned frame-verifiable specification improves coverage but not interval reliability, nearly doubling FA Ep.\ and more than doubling Macro FPR. Grounding raises Precision and F1 at a small Recall cost but still leaves FA Ep.\ high. Workflow Verify and Grounded Verify apply no temporal control, so their timestamp-level scores measure the verifier output itself, before any alert policy acts on~it. Only the temporal stage brings the two together, the first to improve coverage and false-alert burden at once. Both halves of the temporal policy are needed: activation alone leaves the alert brittle, since clearing on the first negative observation costs Segment Recall, exactly what the clearing tolerance protects. Isolating the temporal stage, \sname{} reduces FA Ep.\ by 65.8\% over Grounded Verify, decreasing in 29 clusters and increasing in none (sign test, $p<10^{-8}$), with an F1 gain of $+0.036$ that excludes zero under the same bootstrap (95\% CI $[0.005,0.065]$). \sname{} also emits fewer intervals while matching more ground truth under strict temporal IoU, as shown in Fig.~\ref{fig:qualitative_examples}. Every workflow parsed and executed, but this is operational rather than semantic validity: three collision or falling-object scenarios became fire-related queries, a planner vocabulary gap left uncorrected in all reported numbers.

\begin{table*}[!b]
    \centering
    \caption{
    \textbf{Temporal control on frozen evidence.}
    Controllers on frozen evidence from the three Qwen3-VL-8B runs, MV and
    EMA at their best F1. MV votes over $w$ frames, EMA smooths at $\theta$.
    Duration Filter, Hangover, and \sname{} clear after $0$, $1$, and~$1$\,s.
    }
    \label{tab:temporal_controls}
    \footnotesize
    \setlength{\tabcolsep}{4.0pt}
    \renewcommand{\arraystretch}{1.2}
    \begin{tabular*}{\textwidth}{
    @{\extracolsep{\fill}}
    lccccccccc
    @{}
    }
    \hline
    Method
    & P
    & R
    & F1
    & Acc
    & FA Ep. $\downarrow$
    & Macro FPR $\downarrow$
    & SegRec $\uparrow$
    & R@tIoU$_{0.3}$ $\uparrow$
    & TTD P90 (s) $\downarrow$ \\
    \hline
    No Control
    & $0.670$ & $0.799$ & $0.676$ & $0.810$
    & $194.0$ & $0.225$ & $0.959$ & $0.739$ & $0.435$ \\
    Duration Filter
    & $\mathbf{0.761}$ & $0.714$ & $0.675$ & $0.856$
    & $69.7$ & $\mathbf{0.086}$ & $0.921$ & $0.726$ & $2.397$ \\
    MV ($w=3$)
    & $0.639$ & $0.761$ & $0.646$ & $0.816$
    & $77.0$ & $0.210$ & $0.874$ & $0.698$ & $0.565$ \\
    EMA ($\alpha=0.5,\theta=0.4$)
    & $0.664$ & $0.831$ & $0.683$ & $0.810$
    & $164.7$ & $0.241$ & $0.959$ & $0.761$ & $0.420$ \\
    Hangover (1\,s)
    & $0.615$ & $\mathbf{0.897}$ & $0.681$ & $0.793$
    & $86.0$ & $0.288$ & $\mathbf{0.962}$ & $0.748$ & $\mathbf{0.363}$ \\
    \sname{} (Full)
    & $0.758$ & $0.775$ & $\mathbf{0.712}$ & $\mathbf{0.867}$
    & $\mathbf{66.3}$ & $0.102$ & $0.934$ & $\mathbf{0.764}$ & $2.395$ \\
    \hline
    \end{tabular*}
\end{table*}

\begin{table*}[!b]
    \centering
    \caption{
    \textbf{Temporal control by backbone.}
        Within each backbone the two variants differ only in temporal control.
        Means over three seeded runs. Bold marks the best of the four Full Model
        rows, not a comparison against Grounded~Verify.
        }
    \label{tab:backbone}
    \footnotesize
    \setlength{\tabcolsep}{3.0pt}
    \renewcommand{\arraystretch}{1.15}
    \begin{tabular*}{\textwidth}{
    @{\extracolsep{\fill}}
    llccccccccc
    @{}
    }
    \hline
    Backbone
    & Variant
    & P
    & R
    & F1
    & Acc
    & FA Ep. $\downarrow$
    & Macro FPR $\downarrow$
    & SegRec $\uparrow$
    & R@tIoU$_{0.3}$ $\uparrow$
    & TTD P90 (s) $\downarrow$ \\
    \hline
    & Grounded Verify
    & $0.670$ & $0.799$ & $0.676$ & $0.810$ & $194.0$
    & $0.225$ & $0.959$ & $0.739$ & $0.435$ \\
    \raisebox{5pt}[0pt][0pt]{Qwen3-VL-8B}
    & Full Model
    & $\mathbf{0.758}$ & $0.775$ & $\mathbf{0.712}$ & $\mathbf{0.867}$
    & $\mathbf{66.3}$ & $\mathbf{0.102}$ & $\mathbf{0.934}$
    & $\mathbf{0.764}$ & $2.395$ \\
    \hline
    & Grounded Verify
    & $0.502$ & $0.707$ & $0.529$ & $0.710$ & $354.7$
    & $0.309$ & $0.849$ & $0.601$ & $0.355$ \\
    \raisebox{5pt}[0pt][0pt]{LLaVA-OneVision-1.5-8B}
    & Full Model
    & $0.557$ & $0.673$ & $0.548$ & $0.755$ & $107.0$
    & $0.194$ & $0.818$ & $0.597$ & $1.702$ \\
    \hline
    & Grounded Verify
    & $0.500$ & $0.731$ & $0.547$ & $0.651$ & $245.0$
    & $0.259$ & $0.846$ & $0.664$ & $0.354$ \\
    \raisebox{5pt}[0pt][0pt]{InternVL3-8B}
    & Full Model
    & $0.572$ & $0.688$ & $0.561$ & $0.693$ & $119.3$
    & $0.152$ & $0.827$ & $0.626$ & $1.950$ \\
    \hline
    & Grounded Verify
    & $0.559$ & $0.804$ & $0.601$ & $0.731$ & $373.3$
    & $0.309$ & $0.931$ & $0.686$ & $0.161$ \\
    \raisebox{5pt}[0pt][0pt]{MiniCPM-V-4.5}
    & Full Model
    & $0.632$ & $\mathbf{0.786}$ & $0.641$ & $0.789$ & $167.3$
    & $0.178$ & $0.921$ & $0.711$ & $\mathbf{0.827}$ \\
    \hline
    \end{tabular*}
\end{table*}

\subsection{Comparison with Temporal Baselines}
\label{sec:temporal_controls}
Fixed-parameter smoothing does not substitute for a duration read from the instruction. Table~\ref{tab:temporal_controls} applies alternative controllers to identical frozen evidence, each at its best-F1 setting, while \sname{} keeps its pre-fixed tolerance. Fixed-parameter smoothers reduce predicted intervals far more than time spent in false alerts: majority voting cuts FA Ep.\ by 60\% while Macro FPR barely falls, and hangover by 56\% while that rate rises. EMA leaves SegRec unchanged but cuts FA Ep.\ by only 15\% and raises Macro FPR. The two duration-conditioned policies cut both by more than half and differ only in clearing. Clearing on the first negative splits a detected State interval into 1.31 alerts on average against 1.05 under the tolerance, which trades 0.016 in Macro FPR for 0.061 in Recall and 0.038 in $\mathrm{R@tIoU}_{0.3}$. TTD shortens when a controller alerts through negative time, so it must be read with Macro FPR. The full controller applied to Direct Prompt evidence cuts FA Ep.\ to 50.7 but lowers Segment Recall to 0.629 and F1 to 0.442, as answers to the full instruction rarely stay positive for $\tau_{\mathrm{on}}$ (supplementary material). The best configuration still emits 54.34 false-alert episodes per negative hour: temporal control alone does not reach a low alert~burden.

\begin{table*}[!t]
    \centering
    \caption{
    \textbf{Full Model by query type, domain, and source.} Three-run means. FA Ep.\ is not comparable across strata.}
    \label{tab:stratified}
    \footnotesize
    \setlength{\tabcolsep}{3.5pt}
    \renewcommand{\arraystretch}{1.15}

    \begin{tabular*}{\textwidth}{
    @{\extracolsep{\fill}}
    lrccccccccc
    @{}
    }
    \hline
    Query type & $N$ & P & R & F1 & Acc & FA Ep. $\downarrow$
    & Macro FPR $\downarrow$ & SegRec $\uparrow$
    & R@tIoU$_{0.3}$ $\uparrow$ & TTD P90 (s) $\downarrow$ \\
    \hline
    Event
    & 50 & $0.774$ & $0.736$ & $0.710$ & $0.895$ & $58.3$
    & $0.057$ & $0.920$ & $0.747$ & $0.594$ \\
    State
    & 50 & $0.743$ & $0.814$ & $0.714$ & $0.840$ & $8.0$
    & $0.146$ & $0.949$ & $0.782$ & $4.196$ \\
    \hline
    \end{tabular*}

    \vspace{4pt}

    \begin{tabular*}{\textwidth}{
    @{\extracolsep{\fill}}
    lrccccccccc
    @{}
    }
    \hline
    Domain & $N$ & P & R & F1 & Acc & FA Ep. $\downarrow$
    & Macro FPR $\downarrow$ & SegRec $\uparrow$
    & R@tIoU$_{0.3}$ $\uparrow$ & TTD P90 (s) $\downarrow$ \\
    \hline
    Industrial
    & 28 & $0.805$ & $0.779$ & $0.759$ & $0.900$ & $23.0$
    & $0.040$ & $0.893$ & $0.786$ & $0.661$ \\
    Public
    & 55 & $0.745$ & $0.778$ & $0.704$ & $0.860$ & $33.3$
    & $0.132$ & $0.934$ & $0.765$ & $2.263$ \\
    Traffic
    & 17 & $0.727$ & $0.760$ & $0.662$ & $0.837$ & $10.0$
    & $0.104$ & $1.000$ & $0.725$ & $5.676$ \\
    \hline
    \end{tabular*}

    \vspace{4pt}

    \begin{tabular*}{\textwidth}{
    @{\extracolsep{\fill}}
    lrccccccccc
    @{}
    }
    \hline
    Source dataset & $N$ & P & R & F1 & Acc & FA Ep. $\downarrow$
    & Macro FPR $\downarrow$ & SegRec $\uparrow$
    & R@tIoU$_{0.3}$ $\uparrow$ & TTD P90 (s) $\downarrow$ \\
    \hline
    AI-Hub
    & 26 & $0.697$ & $0.707$ & $0.613$ & $0.816$ & $10.7$
    & $0.139$ & $0.962$ & $0.718$ & $4.186$ \\
    NWPU Campus
    &  9 & $0.755$ & $0.917$ & $0.754$ & $0.785$ & $0.7$
    & $0.297$ & $1.000$ & $0.778$ & $2.646$ \\
    iSafetyBench
    & 13 & $0.871$ & $0.935$ & $0.881$ & $0.934$ & $2.0$
    & $0.049$ & $0.958$ & $0.792$ & $0.303$ \\
    UCF-Crime
    & 28 & $0.780$ & $0.737$ & $0.709$ & $0.885$ & $42.0$
    & $0.070$ & $0.925$ & $0.742$ & $3.251$ \\
    WEDA-FALL
    &  7 & $0.844$ & $0.823$ & $0.811$ & $0.912$ & $1.0$
    & $0.044$ & $1.000$ & $0.952$ & $0.657$ \\
    YouTube
    & 17 & $0.696$ & $0.726$ & $0.677$ & $0.891$ & $10.0$
    & $0.057$ & $0.824$ & $0.765$ & $0.427$ \\
    \hline
    \end{tabular*}
\end{table*}

\begin{table*}[!t]
    \centering
    \caption{
    \textbf{Task-compatibility references.} External methods on the three archived frame streams, run natively and scored by the same evaluator. Outputs are thresholded and parsed into intervals, so rows reflect behavior after adaptation, not architectural quality.
    }
    \label{tab:external}
    \footnotesize
    \setlength{\tabcolsep}{3.0pt}
    \renewcommand{\arraystretch}{1.2}
    \begin{tabular*}{\textwidth}{
    @{\extracolsep{\fill}}
    lccccccccc
    @{}
    }
    \hline
    Method
    & P
    & R
    & F1
    & Acc
    & FA Ep. $\downarrow$
    & Macro FPR $\downarrow$
    & SegRec $\uparrow$
    & R@tIoU$_{0.3}$ $\uparrow$
    & TTD P90 (s) $\downarrow$ \\
    \hline
    VadCLIP-UCF
    & $0.200$ & $0.355$ & $0.215$ & $0.611$
    & $3.0$ & $0.294$ & $0.396$ & $0.220$ & $0.534$ \\
    LAVAD-8B (adapted)
    & $0.281$ & $0.475$ & $0.290$ & $0.573$
    & $319.3$ & $0.410$ & $0.613$ & $0.330$ & $0.750$ \\
    Video-LLaVA-7B + workflow prompt
    & $0.353$ & $0.894$ & $0.447$ & $0.430$
    & $114.7$ & $0.826$ & $0.912$ & $0.469$ & $0.138$ \\
    VideoLLM-online + workflow prompt
    & $0.324$ & $0.657$ & $0.368$ & $0.489$
    & $768.0$ & $0.587$ & $0.792$ & $0.399$ & $1.032$ \\
    \hline
    \sname{} (Full)
    & $0.758$ & $0.775$ & $0.712$ & $0.867$
    & $66.3$ & $0.102$ & $0.934$ & $0.764$ & $2.395$ \\
    \hline
    \end{tabular*}
\end{table*}

\subsection{Results Across VLM Backbones}
\label{sec:backbone}
Temporal control reduces false-alert episodes by 51.3--69.8\% in every one of four VLM backbones \cite{bai2025qwen3vl,an2025llavaonevision15,zhu2025internvl3,yu2025minicpmv45}, so the stage is not specific to one model, as shown in Table~\ref{tab:backbone}. Among the Full Model configurations, Qwen3-VL-8B performs best on every metric except Recall and detection delay, both favoring MiniCPM-V-4.5. Grounded Verify and Full Model differ only in temporal alert control, and the Full Model improves both F1 and Accuracy, a gain not explained solely by more conservative positive prediction: the false-alert reduction is an order of magnitude larger than the accompanying relative Recall loss of 2.2--5.9\%. The principal additional cost is detection delay, which lengthens in every backbone. Backbones differ mainly in how readily they answer positively, trading detection speed against false alerts. MiniCPM-V-4.5 attains the highest Recall and shortest TTD P90 but produces far more false-alert episodes than the more conservative Qwen3-VL-8B. InternVL3-8B generates valid workflows for only 86.7 of 100 scenarios per run against at least 97 for the others. Those failures stay in the denominator as misses, dropping its Accuracy below LLaVA-OneVision's despite a lower Macro FPR. Because the planner and verifier are replaced together, the comparison does not isolate their contributions. This transfer holds within the evaluated instruction families and clip lengths, since the duration comes from the instruction rather than per-model tuning.

\subsection{Analysis}
\label{sec:stratified}
Splitting the same runs by query type locates the detection delay and shows what causes it, as reported in Table~\ref{tab:stratified}. Event and State queries reach similar F1 but different reliability profiles. Event activates on the first positive observation, since $\tau_{\mathrm{on}}=0$, so the controller adds no delay. State's added delay comes from the one-sided tolerance of Sec.~\ref{sec:alert_generation}, where a single negative observation resets $d_t^+$ before activation, a property of the fixed clearing rule rather than of the instruction-derived duration. This is a real cost. Against Grounded Verify, Segment Recall falls from 0.959 to 0.934, so the delay costs detections outright rather than merely shifting them later. The cost is concentrated, though: 69\% of detected State intervals alert with no delay beyond the instructed duration, and the long tail comes from seven mostly long-interval scenarios, while State FA Ep.\ falls from 135.7 to 8.0 (supplementary material). The two types also fail differently, Event generating many short false intervals and State fewer but longer ones. No single stratum carries the aggregate: domain and source performance vary widely, yet each panel's largest group sits within 0.01 of the overall F1. iSafetyBench's strong performance should be read with caution, since a pilot there motivated the grounding-hint design. These strata characterize benchmark heterogeneity, not transfer to unseen sources.

\subsection{External Methods}
\label{sec:external}
No existing method takes an instruction and returns alert intervals over a stream, including the online detection and grounding methods of Sec.~\ref{sec:related_work}, so Table~\ref{tab:external} records task compatibility rather than a ranking. VadCLIP \cite{wu2024vadclip}, LAVAD \cite{zanella2024harnessing}, Video-LLaVA \cite{lin2024videollava}, and VideoLLM-online \cite{chen2024videollmonline} are evaluated over the same three archived frame streams, with identical timestamps, annotations, and interval evaluator, while retaining their native protocols. These rows, like ours, reflect the latency-induced sampling cadence of the archived streams rather than fixed-rate replay, and sparse sampling may reduce sensitivity to short events. The thresholds and parsing rules that turn each native output into intervals are ours, so every row reflects one adaptation. VadCLIP and LAVAD are query-independent by construction, so their rows bound what anomaly scoring alone reaches on instruction-conditioned scenarios. VadCLIP emits few false-alert episodes yet reaches a high Macro FPR, so intervals that graze ground truth still extend well beyond it. The clip-conditioned models show why we verify per frame. Video-LLaVA sees multiple frames per decision, yet its recall under one-to-one matching at temporal IoU 0.3 falls well below ours, so its short TTD P90 reflects broad early positivity rather than localized~detection. Window length is also not free: it must cover the longest duration a query names, which requires parsing that duration from the instruction.

\section{Discussion and Conclusion}
Every alert an operator dismisses erodes trust, so a monitor accurate on paper but noisy in practice gets tuned down or ignored. Per-frame sensitivity without asymmetric clearing fragments the alert. This is why a planned prompt raises coverage and false alerts together, and decoupling removes this failure mode by moving alert timing out of the verifier. Beyond that stage the constraint is evidence quality, since even the best controller on this frozen evidence leaves a substantial alert rate. Queries come from a single author and intervals were not adjudicated. Query-design bias, concurrent-camera serving, operator response, and causal attribution beyond stage-level diagnosis remain unmeasured. The benchmark covers clips where the queried condition occurs, the regime in which false alerts are hardest to suppress. It does not cover prolonged negative-only operation across site-disjoint cameras. It was not pruned to the planner vocabulary, so the mishandled collision and falling-object scenarios stay in every reported number, though correcting them perfectly would add at most 0.03 to macro F1. The 54.34 false-alert episodes per negative hour likewise come from inactive portions of positive-containing clips, so they reflect negative exposure rather than deployed alert volume. Deployment would still need workflow review and human oversight. Against direct prompting, the full workflow cuts false alerts 47\% while raising Segment Recall to 0.934.

\section*{Acknowledgments}
This work was partly supported by the Institute of Information \& Communications Technology Planning \& Evaluation (IITP)-Global Data-X Leader HRD program grant funded by the Korea government (MSIT) (IITP-2026-RS-2024-00441244) and the National Research Foundation of Korea (NRF) grant funded by the Korea government (MSIT) (RS-2026-25608412). This research used datasets from The Open AI Dataset Project (AI-Hub, S. Korea): Abnormal Behavior CCTV Video~\cite{aihub171}, Intelligent Surveillance Service CCTV Video Data~\cite{aihub71850}, and Multi-angle CCTV Daily-life Safety Data~\cite{aihub71953}, constructed with funding from the Ministry of Science and ICT (MSIT) and supported by the National Information Society Agency (NIA). All data information can be accessed through `AI-Hub (www.aihub.or.kr)'.

{
    \small
    \bibliographystyle{ieeenat_fullname}
    \bibliography{main}
}

\clearpage
\newgeometry{margin=0.85in,twocolumn=false}
\onecolumn
\appendix

\microtypesetup{protrusion=true,expansion=true}
\renewcommand{\sname}{\textsc{Instruct2Alert}}
\captionsetup{font=inherit,labelsep=stdcolon,skip=10pt,position=bottom}
\setlength{\belowcaptionskip}{4pt}
\makeatletter
\renewcommand\section{\@startsection{section}{1}{\z@}{-3.5ex \@plus -1ex \@minus -.2ex}{2.3ex \@plus.2ex}{\normalfont\Large\bfseries}}
\makeatother
\setlength{\parindent}{1em}
\setlength{\parskip}{0pt}
\setlength{\textfloatsep}{10pt plus 2pt minus 2pt}
\setlength{\floatsep}{8pt plus 2pt minus 2pt}
\setlength{\intextsep}{8pt plus 2pt minus 2pt}
\raggedbottom

\begin{center}
{\Large\bfseries Supplementary Material}
\end{center}
\vspace{6pt}

\section{Benchmark Construction and Evaluation Protocol}
\label{sec:benchmark_evaluation_documentation}

\noindent\textbf{Composition.}
The benchmark contains 100 video--query scenarios from 85 videos: 71 videos
support one scenario, 13 support two, and one supports three. About 150
candidate videos were reviewed manually, excluding clips with poor quality,
ambiguous temporal boundaries, or apparent duplication, although no exhaustive
automated duplicate search was performed. Scenarios from the same video are
grouped in the uncertainty analysis. Queries and annotations were not adjusted
to model predictions, and only a preliminary iSafetyBench pilot informed the
grounding-hint design.

\medskip
\noindent\textbf{Annotation protocol.}
All scenarios were annotated at native frame resolution under a fixed
protocol. An interval begins when the queried condition becomes observable and
ends when it no longer holds. For duration-conditioned State scenarios, the
onset is shifted by the required duration only when the condition persists that
long, and shorter occurrences are negative. No clearing tolerance is applied to
ground truth.

\medskip
\noindent\textbf{Inter-annotator agreement.}
Two independent annotators relabeled 50 scenarios each from the protocol and
queries alone, recording boundaries in 0.5\,s steps (A) and at frame resolution
(B). Mean temporal IoU with the original annotations was 0.853 (median 0.910,
0.811 for A and 0.895 for B), with 96 of 100 scenarios above 0.5 and mean onset
and offset deviations of 0.76\,s and 0.84\,s. Event disagreement concentrates
on offsets (0.96\,s against 0.33\,s), most of all for assault events with
ambiguous endings, whereas State onsets differ more (1.20\,s against 0.72\,s).
Only scenario 34 received a different number of intervals. The original
annotations were retained without adjudication.

\medskip
\noindent\textbf{Evaluation scope.}
Every scenario contains at least one positive interval, so the benchmark
measures detection and false activation within scenario-conditioned clips, not
prolonged negative-only operation, unseen cameras, or multi-camera deployment.

\medskip
\noindent\textbf{Interval matching and boundary diagnostics.}
For scenario $m$, let $G_m$ and $P_m$ denote the ground-truth and predicted
alert intervals. Let $\mathcal{M}^{+}_m$ be a maximum-cardinality one-to-one
matching between intervals with positive temporal overlap, with ties resolved
by maximum total temporal IoU. For interval $x$, let $s(x)$ and $e(x)$ denote
its onset and offset. For ground-truth interval $g$, let $d_m(g)$ denote the
delay from $s(g)$ to the earliest positive prediction within $g$, and
$d_m(g)=\infty$ if no such prediction occurs.

\[
\begin{aligned}
N_G
&=
\sum_m |G_m|,
\\
N_M
&=
\sum_m |\mathcal{M}^{+}_m|,
\\
\mathrm{OnsetMAE}
&=
\frac{
\displaystyle
\sum_m
\sum_{(p,g)\in\mathcal{M}^{+}_m}
|s(p)-s(g)|
}{
N_M
},
\\
\mathrm{OffsetMAE}
&=
\frac{
\displaystyle
\sum_m
\sum_{(p,g)\in\mathcal{M}^{+}_m}
|e(p)-e(g)|
}{
N_M
},
\\
\mathrm{DetRec}@\Delta
&=
\frac{
\displaystyle
\sum_m
\sum_{g\in G_m}
\mathbf{1}\!\left[d_m(g)\leq\Delta\right]
}{
N_G
}.
\end{aligned}
\]

Tables use $\Delta=3$\,s, and Fig.~\ref{fig:supp_detrec_delta} varies it.
Unlike $\mathcal{M}^{0.3}_m$ in the main paper, $\mathcal{M}^{+}_m$ admits any
positive overlap, so the MAEs are conditional on each method's matched
intervals. DetRec@$\Delta$ counts missed intervals as failures, complementing
TTD P90, the 90th percentile of $d_m(g)$ over a scenario's detected intervals.
As in the main paper, a scenario with no detected interval enters the TTD P90
macro average with 0, so TTD P90 shortens when detections drop.

\medskip
\noindent\textbf{Fragmentation diagnostics.}
Let $D_m=\{g\in G_m: d_m(g)<\infty\}$ be the detected ground-truth intervals of
scenario $m$, $\pi_m(g)$ the number of predicted intervals sharing a sampled
timestamp with $g$, and $c_m(g)$ the share of sampled timestamps in
$[s(g)+d_m(g),\,e(g)]$ under alert. Then
\[
\begin{aligned}
\mathrm{Pieces}
&= \frac{\sum_m \sum_{g\in D_m} \pi_m(g)}{\sum_m |D_m|},
&
\mathrm{Split}
&= \frac{\sum_m \sum_{g\in D_m} \mathbf{1}\!\left[\pi_m(g)\geq 2\right]}{\sum_m |D_m|},
\\
\mathrm{Extra}
&= \sum_m \sum_{g\in D_m} \left(\pi_m(g)-1\right),
&
\mathrm{Cov.}
&= \frac{\sum_m \sum_{g\in D_m} c_m(g)}{\sum_m |D_m|}.
\end{aligned}
\]
Pieces and Split capture how often one detected interval breaks into several
alerts, Extra is the run total of surplus alerts, and Cov.\ is the coverage
after detection.

\section{Detailed Experimental Results}
\label{sec:detailed_results}

Values are mean $\pm$ sample standard deviation over three runs (seeds 2027, 2028, and 2029), rounded once. P, R, F1, Acc, Macro FPR, and TTD P90 are macro-averaged over scenarios, FA Ep.\ is summed per run, and SegRec, $\mathrm{R@tIoU}_{0.3}$, and DetRec@3s are pooled over ground-truth intervals. Workflow-generation failures count as misses. Two-block tables report timestamp-level metrics in the upper block and interval-level metrics in the lower block.

\begin{table}[H]
    \centering
    \caption{
    \textbf{Detailed staged ablation.} The staged variants of Table~2 in the main paper.
    }
    \label{tab:ablation_detailed}
    \footnotesize
    \setlength{\tabcolsep}{5pt}
    \renewcommand{\arraystretch}{1.05}
    \begin{tabular*}{\textwidth}{
    @{\extracolsep{\fill}}
    lcccccc
    @{}
    }
    \hline
    Method
    & P & R & F1 & Acc
    & FA Ep. $\downarrow$ & Macro FPR $\downarrow$ \\
    \hline
    Direct Prompt
    & $0.558 \pm 0.023$
    & $0.503 \pm 0.029$
    & $0.462 \pm 0.022$
    & $0.774 \pm 0.004$
    & $125.7 \pm 23.3$
    & $0.116 \pm 0.007$ \\

    Workflow Verify
    & $0.619 \pm 0.015$
    & $\mathbf{0.818 \pm 0.010}$
    & $0.652 \pm 0.008$
    & $0.791 \pm 0.001$
    & $221.3 \pm 18.1$
    & $0.278 \pm 0.003$ \\

    Workflow + Onset
    & $0.665 \pm 0.019$
    & $0.734 \pm 0.009$
    & $0.636 \pm 0.010$
    & $0.832 \pm 0.003$
    & $103.0 \pm 11.4$
    & $0.147 \pm 0.002$ \\

    Grounded Verify
    & $0.670 \pm 0.021$
    & $0.799 \pm 0.010$
    & $0.676 \pm 0.014$
    & $0.810 \pm 0.003$
    & $194.0 \pm 10.5$
    & $0.225 \pm 0.002$ \\

    \sname{} (Full)
    & $\mathbf{0.758 \pm 0.026}$
    & $0.775 \pm 0.008$
    & $\mathbf{0.712 \pm 0.013}$
    & $\mathbf{0.867 \pm 0.005}$
    & $\mathbf{66.3 \pm 1.2}$
    & $\mathbf{0.102 \pm 0.003}$ \\
    \hline
    \end{tabular*}

    \vspace{4pt}

    \setlength{\tabcolsep}{5pt}
    \begin{tabular*}{\textwidth}{
    @{\extracolsep{\fill}}
    lcccccc
    @{}
    }
    \hline
    Method
    & SegRec $\uparrow$
    & TTD P90 (s) $\downarrow$
    & R@tIoU$_{0.3}$ $\uparrow$
    & Onset MAE (s) $\downarrow$
    & Offset MAE (s) $\downarrow$
    & DetRec@3s $\uparrow$ \\
    \hline
    Direct Prompt
    & $0.745 \pm 0.028$
    & $1.834 \pm 0.124$
    & $0.462 \pm 0.043$
    & $8.45 \pm 0.55$
    & $5.71 \pm 0.26$
    & $0.642 \pm 0.025$ \\

    Workflow Verify
    & $0.940 \pm 0.005$
    & $0.333 \pm 0.067$
    & $0.736 \pm 0.009$
    & $6.94 \pm 0.30$
    & $4.25 \pm 0.25$
    & $\mathbf{0.912 \pm 0.011}$ \\

    Workflow + Onset
    & $0.881 \pm 0.014$
    & $1.447 \pm 0.104$
    & $0.682 \pm 0.005$
    & $5.79 \pm 0.70$
    & $4.41 \pm 0.27$
    & $0.805 \pm 0.022$ \\

    Grounded Verify
    & $\mathbf{0.959 \pm 0.020}$
    & $0.435 \pm 0.093$
    & $0.739 \pm 0.005$
    & $7.24 \pm 1.15$
    & $4.29 \pm 0.68$
    & $0.909 \pm 0.011$ \\

    \sname{} (Full)
    & $0.934 \pm 0.019$
    & $2.395 \pm 0.447$
    & $\mathbf{0.764 \pm 0.016}$
    & $\mathbf{5.04 \pm 0.35}$
    & $\mathbf{3.44 \pm 0.13}$
    & $0.843 \pm 0.014$ \\
    \hline
    \end{tabular*}
\end{table}

\begin{table}[H]
    \centering
    \caption{
    \textbf{Detailed domain and source decomposition.} Full Model by video
    domain and source dataset. $N$ is the number of scenarios, and FA Ep.\ is
    summed within each stratum. iSafetyBench results should be read with
    caution, since a pilot on that source informed the grounding-hint design.
    }
    \label{tab:domain_source_detailed}
    \footnotesize
    \setlength{\tabcolsep}{4pt}
    \renewcommand{\arraystretch}{1.05}

    \begin{tabular*}{\textwidth}{
    @{\extracolsep{\fill}}
    lrcccccc
    @{}
    }
    \hline
    Domain & $N$ & P & R & F1 & Acc
    & FA Ep. $\downarrow$ & Macro FPR $\downarrow$ \\
    \hline
    Industrial
    & 28 & $0.805 \pm 0.064$ & $0.779 \pm 0.001$
    & $0.759 \pm 0.017$ & $0.900 \pm 0.004$
    & $23.0 \pm 2.6$ & $0.040 \pm 0.003$ \\
    Public
    & 55 & $0.745 \pm 0.012$ & $0.778 \pm 0.011$
    & $0.704 \pm 0.014$ & $0.860 \pm 0.008$
    & $33.3 \pm 1.5$ & $0.132 \pm 0.007$ \\
    Traffic
    & 17 & $0.727 \pm 0.037$ & $0.760 \pm 0.016$
    & $0.662 \pm 0.012$ & $0.837 \pm 0.005$
    & $10.0 \pm 2.0$ & $0.104 \pm 0.006$ \\
    \hline
    \end{tabular*}

    \vspace{4pt}

    \begin{tabular*}{\textwidth}{
    @{\extracolsep{\fill}}
    lrcccccc
    @{}
    }
    \hline
    Domain & $N$ & SegRec $\uparrow$ & TTD P90 (s) $\downarrow$
    & R@tIoU$_{0.3}$ $\uparrow$ & Onset MAE (s) $\downarrow$
    & Offset MAE (s) $\downarrow$ & DetRec@3s $\uparrow$ \\
    \hline
    Industrial
    & 28 & $0.893 \pm 0.062$ & $0.661 \pm 0.288$
    & $0.786 \pm 0.000$ & $2.477 \pm 0.148$
    & $0.849 \pm 0.232$ & $0.845 \pm 0.041$ \\
    Public
    & 55 & $0.934 \pm 0.016$ & $2.263 \pm 0.906$
    & $0.765 \pm 0.034$ & $5.177 \pm 0.628$
    & $3.801 \pm 0.363$ & $0.831 \pm 0.034$ \\
    Traffic
    & 17 & $1.000 \pm 0.000$ & $5.676 \pm 0.236$
    & $0.725 \pm 0.034$ & $8.360 \pm 0.391$
    & $6.029 \pm 0.235$ & $0.882 \pm 0.000$ \\
    \hline
    \end{tabular*}

    \vspace{4pt}

    \begin{tabular*}{\textwidth}{
    @{\extracolsep{\fill}}
    lrcccccc
    @{}
    }
    \hline
    Source dataset & $N$ & P & R & F1 & Acc
    & FA Ep. $\downarrow$ & Macro FPR $\downarrow$ \\
    \hline
    AI-Hub
    & 26 & $0.697 \pm 0.014$ & $0.707 \pm 0.016$
    & $0.613 \pm 0.013$ & $0.816 \pm 0.004$
    & $10.7 \pm 1.5$ & $0.139 \pm 0.001$ \\
    NWPU Campus
    & 9 & $0.755 \pm 0.005$ & $0.917 \pm 0.008$
    & $0.754 \pm 0.011$ & $0.785 \pm 0.007$
    & $0.7 \pm 0.6$ & $0.297 \pm 0.035$ \\
    iSafetyBench
    & 13 & $0.871 \pm 0.027$ & $0.935 \pm 0.031$
    & $0.881 \pm 0.025$ & $0.934 \pm 0.001$
    & $2.0 \pm 1.0$ & $0.049 \pm 0.004$ \\
    UCF-Crime
    & 28 & $0.780 \pm 0.030$ & $0.737 \pm 0.011$
    & $0.709 \pm 0.015$ & $0.885 \pm 0.007$
    & $42.0 \pm 2.6$ & $0.070 \pm 0.003$ \\
    WEDA-FALL
    & 7 & $0.844 \pm 0.030$ & $0.823 \pm 0.042$
    & $0.811 \pm 0.036$ & $0.912 \pm 0.018$
    & $1.0 \pm 0.0$ & $0.044 \pm 0.010$ \\
    YouTube
    & 17 & $0.696 \pm 0.109$ & $0.726 \pm 0.012$
    & $0.677 \pm 0.030$ & $0.891 \pm 0.007$
    & $10.0 \pm 0.0$ & $0.057 \pm 0.005$ \\
    \hline
    \end{tabular*}

    \vspace{4pt}

    \begin{tabular*}{\textwidth}{
    @{\extracolsep{\fill}}
    lrcccccc
    @{}
    }
    \hline
    Source dataset & $N$ & SegRec $\uparrow$ & TTD P90 (s) $\downarrow$
    & R@tIoU$_{0.3}$ $\uparrow$ & Onset MAE (s) $\downarrow$
    & Offset MAE (s) $\downarrow$ & DetRec@3s $\uparrow$ \\
    \hline
    AI-Hub
    & 26 & $0.962 \pm 0.000$ & $4.186 \pm 0.116$
    & $0.718 \pm 0.022$ & $6.879 \pm 1.141$
    & $5.859 \pm 0.194$ & $0.833 \pm 0.044$ \\
    NWPU Campus
    & 9 & $1.000 \pm 0.000$ & $2.646 \pm 0.093$
    & $0.778 \pm 0.000$ & $12.162 \pm 1.009$
    & $5.006 \pm 0.122$ & $0.852 \pm 0.064$ \\
    iSafetyBench
    & 13 & $0.958 \pm 0.036$ & $0.303 \pm 0.009$
    & $0.792 \pm 0.036$ & $1.078 \pm 0.156$
    & $1.102 \pm 0.215$ & $0.938 \pm 0.000$ \\
    UCF-Crime
    & 28 & $0.925 \pm 0.019$ & $3.251 \pm 1.548$
    & $0.742 \pm 0.032$ & $6.105 \pm 1.028$
    & $3.879 \pm 0.510$ & $0.796 \pm 0.019$ \\
    WEDA-FALL
    & 7 & $1.000 \pm 0.000$ & $0.657 \pm 0.076$
    & $0.952 \pm 0.082$ & $1.241 \pm 0.315$
    & $0.460 \pm 0.052$ & $1.000 \pm 0.000$ \\
    YouTube
    & 17 & $0.824 \pm 0.102$ & $0.427 \pm 0.466$
    & $0.765 \pm 0.000$ & $0.802 \pm 0.451$
    & $1.004 \pm 0.170$ & $0.784 \pm 0.034$ \\
    \hline
    \end{tabular*}
\end{table}

\begin{table}[H]
    \centering
    \caption{
    \textbf{Detailed Event--State decomposition.} Full Model split into
    instantaneous Event and duration-conditioned State queries.
    }
    \label{tab:event_state_detailed}
    \footnotesize
    \setlength{\tabcolsep}{5pt}
    \renewcommand{\arraystretch}{1.05}
    \begin{tabular*}{\textwidth}{
    @{\extracolsep{\fill}}
    lcccccc
    @{}
    }
    \hline
    Type
    & P & R & F1 & Acc
    & FA Ep. $\downarrow$ & Macro FPR $\downarrow$ \\
    \hline
    Event
    & $0.774 \pm 0.045$
    & $0.736 \pm 0.025$
    & $0.710 \pm 0.030$
    & $0.895 \pm 0.006$
    & $58.3 \pm 1.2$
    & $0.057 \pm 0.002$ \\

    State
    & $0.743 \pm 0.006$
    & $0.814 \pm 0.011$
    & $0.714 \pm 0.008$
    & $0.840 \pm 0.005$
    & $8.0 \pm 0.0$
    & $0.146 \pm 0.007$ \\
    \hline
    \end{tabular*}

    \vspace{4pt}

    \setlength{\tabcolsep}{5pt}
    \begin{tabular*}{\textwidth}{
    @{\extracolsep{\fill}}
    lcccccc
    @{}
    }
    \hline
    Type
    & SegRec $\uparrow$
    & TTD P90 (s) $\downarrow$
    & R@tIoU$_{0.3}$ $\uparrow$
    & Onset MAE (s) $\downarrow$
    & Offset MAE (s) $\downarrow$
    & DetRec@3s $\uparrow$ \\
    \hline
    Event
    & $0.920 \pm 0.039$
    & $0.594 \pm 0.173$
    & $0.747 \pm 0.021$
    & $2.20 \pm 0.15$
    & $1.66 \pm 0.14$
    & $0.864 \pm 0.028$ \\

    State
    & $0.949 \pm 0.011$
    & $4.196 \pm 1.053$
    & $0.782 \pm 0.029$
    & $7.86 \pm 0.55$
    & $5.20 \pm 0.40$
    & $0.821 \pm 0.029$ \\
    \hline
    \end{tabular*}
\end{table}

\begin{table}[H]
    \centering
    \caption{
    \textbf{Detailed backbone comparison.} Grounded Verify and Full Model on
    four VLM backbones. Planner and verifier are separate instances of the same
    model, so each row reflects end-to-end substitution, and the two variants
    differ only in temporal control.
    }
    \label{tab:backbone_detailed}
    \footnotesize
    \setlength{\tabcolsep}{5pt}
    \renewcommand{\arraystretch}{1.05}
    \begin{tabular*}{\textwidth}{
    @{\extracolsep{\fill}}
    lcccccc
    @{}
    }
    \hline
    Variant & P & R & F1 & Acc
    & FA Ep. $\downarrow$ & Macro FPR $\downarrow$ \\
    \hline
    \multicolumn{7}{@{}l}{\emph{Qwen3-VL-8B}} \\
    Grounded Verify
    & $0.670 \pm 0.021$
    & $0.799 \pm 0.010$
    & $0.676 \pm 0.014$
    & $0.810 \pm 0.003$
    & $194.0 \pm 10.5$
    & $0.225 \pm 0.002$ \\
    Full Model
    & $0.758 \pm 0.026$
    & $0.775 \pm 0.008$
    & $0.712 \pm 0.013$
    & $0.867 \pm 0.005$
    & $66.3 \pm 1.2$
    & $0.102 \pm 0.003$ \\

    \multicolumn{7}{@{}l}{\emph{LLaVA-OneVision-1.5-8B}} \\
    Grounded Verify
    & $0.502 \pm 0.014$
    & $0.707 \pm 0.031$
    & $0.529 \pm 0.018$
    & $0.710 \pm 0.021$
    & $354.7 \pm 20.5$
    & $0.309 \pm 0.020$ \\
    Full Model
    & $0.557 \pm 0.010$
    & $0.673 \pm 0.029$
    & $0.548 \pm 0.017$
    & $0.755 \pm 0.021$
    & $107.0 \pm 15.6$
    & $0.194 \pm 0.016$ \\

    \multicolumn{7}{@{}l}{\emph{InternVL3-8B}} \\
    Grounded Verify
    & $0.500 \pm 0.006$
    & $0.731 \pm 0.006$
    & $0.547 \pm 0.002$
    & $0.651 \pm 0.004$
    & $245.0 \pm 8.7$
    & $0.259 \pm 0.011$ \\
    Full Model
    & $0.572 \pm 0.008$
    & $0.688 \pm 0.005$
    & $0.561 \pm 0.003$
    & $0.693 \pm 0.010$
    & $119.3 \pm 5.5$
    & $0.152 \pm 0.015$ \\

    \multicolumn{7}{@{}l}{\emph{MiniCPM-V-4.5}} \\
    Grounded Verify
    & $0.559 \pm 0.005$
    & $0.804 \pm 0.007$
    & $0.601 \pm 0.003$
    & $0.731 \pm 0.007$
    & $373.3 \pm 47.4$
    & $0.309 \pm 0.004$ \\
    Full Model
    & $0.632 \pm 0.004$
    & $0.786 \pm 0.008$
    & $0.641 \pm 0.003$
    & $0.789 \pm 0.008$
    & $167.3 \pm 27.8$
    & $0.178 \pm 0.006$ \\
    \hline
    \end{tabular*}

    \vspace{4pt}

    \setlength{\tabcolsep}{5pt}
    \begin{tabular*}{\textwidth}{
    @{\extracolsep{\fill}}
    lcccccc
    @{}
    }
    \hline
    Variant & SegRec $\uparrow$
    & TTD P90 (s) $\downarrow$
    & R@tIoU$_{0.3}$ $\uparrow$
    & Onset MAE (s) $\downarrow$
    & Offset MAE (s) $\downarrow$
    & DetRec@3s $\uparrow$ \\
    \hline
    \multicolumn{7}{@{}l}{\emph{Qwen3-VL-8B}} \\
    Grounded Verify
    & $0.959 \pm 0.020$
    & $0.435 \pm 0.093$
    & $0.739 \pm 0.005$
    & $7.235 \pm 1.153$
    & $4.295 \pm 0.681$
    & $0.909 \pm 0.011$ \\
    Full Model
    & $0.934 \pm 0.019$
    & $2.395 \pm 0.447$
    & $0.764 \pm 0.016$
    & $5.045 \pm 0.345$
    & $3.437 \pm 0.135$
    & $0.843 \pm 0.014$ \\

    \multicolumn{7}{@{}l}{\emph{LLaVA-OneVision-1.5-8B}} \\
    Grounded Verify
    & $0.849 \pm 0.009$
    & $0.355 \pm 0.139$
    & $0.601 \pm 0.029$
    & $9.015 \pm 0.875$
    & $6.289 \pm 0.726$
    & $0.818 \pm 0.027$ \\
    Full Model
    & $0.818 \pm 0.014$
    & $1.702 \pm 0.224$
    & $0.597 \pm 0.030$
    & $6.404 \pm 0.698$
    & $5.838 \pm 0.389$
    & $0.748 \pm 0.029$ \\

    \multicolumn{7}{@{}l}{\emph{InternVL3-8B}} \\
    Grounded Verify
    & $0.846 \pm 0.011$
    & $0.354 \pm 0.164$
    & $0.664 \pm 0.014$
    & $6.876 \pm 0.178$
    & $4.001 \pm 0.603$
    & $0.836 \pm 0.011$ \\
    Full Model
    & $0.827 \pm 0.029$
    & $1.950 \pm 0.068$
    & $0.626 \pm 0.005$
    & $5.769 \pm 0.589$
    & $3.905 \pm 0.398$
    & $0.742 \pm 0.020$ \\

    \multicolumn{7}{@{}l}{\emph{MiniCPM-V-4.5}} \\
    Grounded Verify
    & $0.931 \pm 0.014$
    & $0.161 \pm 0.017$
    & $0.686 \pm 0.027$
    & $6.347 \pm 0.298$
    & $5.240 \pm 0.287$
    & $0.928 \pm 0.020$ \\
    Full Model
    & $0.921 \pm 0.011$
    & $0.827 \pm 0.189$
    & $0.711 \pm 0.024$
    & $4.545 \pm 1.033$
    & $4.744 \pm 0.724$
    & $0.877 \pm 0.016$ \\
    \hline
    \end{tabular*}
\end{table}

\begin{table}[H]
    \centering
    \caption{
    \textbf{Backbone serving configurations.} All backbones reuse the archived
    Qwen3-VL-8B frame schedules for aligned evaluation.
    }
    \label{tab:backbone_serving}
    \small
    \setlength{\tabcolsep}{5pt}
    \renewcommand{\arraystretch}{1.05}
    \begin{tabular}{
        p{0.30\textwidth}
        p{0.20\textwidth}
        p{0.38\textwidth}}
        \hline
        Backbone
        & Serving mode
        & Context configuration
        \\
        \hline

        Qwen3-VL-8B
        & vLLM
        & 8,192-token runtime cap
        \\

        LLaVA-OneVision-1.5-8B
        & Transformers fallback
        & 32,768-token native limit
        \\

        InternVL3-8B
        & vLLM
        & 20,480-token runtime cap
        \\

        MiniCPM-V-4.5
        & vLLM
        & 8,192-token runtime cap, thinking disabled
        \\
        \hline
    \end{tabular}
\end{table}

\begin{table}[H]
    \centering
    \caption{
    \textbf{Parser failure counts.} Verifier outputs not starting with
    \texttt{Yes} or \texttt{No} are parser failures and count as negative
    evidence. Totals over three runs.
    }
    \label{tab:parser_failure_counts}
    \small
    \setlength{\tabcolsep}{5pt}
    \renewcommand{\arraystretch}{1.05}
    \begin{tabular}{lrrrr}
        \hline
        Backbone / configuration
        & Verifier calls
        & Leading \texttt{Yes}
        & Leading \texttt{No}
        & Parser failures \\
        \hline

        Qwen3-VL-8B main
        & 42,656 & 16,468 & 26,188 & 0 \\

        LLaVA-OneVision-1.5-8B
        & 40,469 & 17,935 & 22,534 & 0 \\

        InternVL3-8B
        & 30,505 & 12,473 & 17,556 & 476 \\

        MiniCPM-V-4.5
        & 41,216 & 18,516 & 22,700 & 0 \\
        \hline
    \end{tabular}
\end{table}

\begin{table}[H]
    \centering
    \caption{
    \textbf{Detailed external-method comparison.} External methods on the same
    archived frame streams and evaluator, with their native protocols.
    VadCLIP and LAVAD are query-independent, and Video-LLaVA and VideoLLM-online
    receive the planner-generated prompt. Zero deviations reflect near-identical
    outputs across streams. No best is marked.
    }
    \label{tab:external_baseline_detailed}
    \footnotesize
    \setlength{\tabcolsep}{5pt}
    \renewcommand{\arraystretch}{1.05}
    \begin{tabular*}{\textwidth}{
    @{\extracolsep{\fill}}
    lcccccc
    @{}
    }
    \hline
    Method
    & P & R & F1 & Acc
    & FA Ep. $\downarrow$ & Macro FPR $\downarrow$ \\
    \hline
    VadCLIP-UCF
    & $0.200 \pm 0.001$
    & $0.355 \pm 0.000$
    & $0.215 \pm 0.001$
    & $0.611 \pm 0.000$
    & $3.0 \pm 0.0$
    & $0.294 \pm 0.002$ \\
    LAVAD-8B (adapted)
    & $0.281 \pm 0.002$
    & $0.475 \pm 0.004$
    & $0.290 \pm 0.002$
    & $0.573 \pm 0.000$
    & $319.3 \pm 0.6$
    & $0.410 \pm 0.000$ \\
    Video-LLaVA
    & $0.353 \pm 0.002$
    & $0.894 \pm 0.006$
    & $0.447 \pm 0.001$
    & $0.430 \pm 0.003$
    & $114.7 \pm 2.1$
    & $0.826 \pm 0.004$ \\
    VideoLLM-online
    & $0.324 \pm 0.005$
    & $0.657 \pm 0.010$
    & $0.368 \pm 0.004$
    & $0.489 \pm 0.003$
    & $768.0 \pm 31.0$
    & $0.587 \pm 0.003$ \\
    \sname{} (Full)
    & $0.758 \pm 0.026$
    & $0.775 \pm 0.008$
    & $0.712 \pm 0.013$
    & $0.867 \pm 0.005$
    & $66.3 \pm 1.2$
    & $0.102 \pm 0.003$ \\
    \hline
    \end{tabular*}

    \vspace{4pt}

    \setlength{\tabcolsep}{4.5pt}
    \begin{tabular*}{\textwidth}{
    @{\extracolsep{\fill}}
    lcccccc
    @{}
    }
    \hline
    Method
    & SegRec $\uparrow$ & TTD P90 (s) $\downarrow$
    & R@tIoU$_{0.3}$ $\uparrow$ & Onset MAE (s) $\downarrow$
    & Offset MAE (s) $\downarrow$ & DetRec@3s $\uparrow$ \\
    \hline
    VadCLIP-UCF
    & $0.396 \pm 0.000$
    & $0.534 \pm 0.008$
    & $0.220 \pm 0.005$
    & $28.24 \pm 0.01$
    & $24.55 \pm 0.02$
    & $0.377 \pm 0.000$ \\
    LAVAD-8B (adapted)
    & $0.613 \pm 0.000$
    & $0.750 \pm 0.008$
    & $0.330 \pm 0.000$
    & $16.81 \pm 0.03$
    & $13.19 \pm 0.01$
    & $0.566 \pm 0.000$ \\
    Video-LLaVA
    & $0.912 \pm 0.005$
    & $0.138 \pm 0.050$
    & $0.469 \pm 0.005$
    & $19.00 \pm 0.11$
    & $17.16 \pm 0.26$
    & $0.903 \pm 0.005$ \\
    VideoLLM-online
    & $0.792 \pm 0.025$
    & $1.032 \pm 0.040$
    & $0.399 \pm 0.005$
    & $10.55 \pm 1.02$
    & $13.34 \pm 0.48$
    & $0.736 \pm 0.016$ \\
    \sname{} (Full)
    & $0.934 \pm 0.019$
    & $2.395 \pm 0.447$
    & $0.764 \pm 0.016$
    & $5.04 \pm 0.35$
    & $3.44 \pm 0.13$
    & $0.843 \pm 0.014$ \\
    \hline
    \end{tabular*}
\end{table}

\begin{table}[H]
    \centering
    \caption{
    \textbf{External-method adaptation.} How each method is mapped onto the
    common protocol. The rules are fixed across the three frame streams.
    }
    \label{tab:external_baseline_adaptation}
    \small
    \setlength{\tabcolsep}{5pt}
    \renewcommand{\arraystretch}{1.05}
    \begin{tabular*}{\textwidth}{
        @{\extracolsep{\fill}}
        >{\raggedright\arraybackslash}p{0.14\textwidth}
        >{\raggedright\arraybackslash}p{0.21\textwidth}
        >{\raggedright\arraybackslash}p{0.40\textwidth}
        >{\raggedright\arraybackslash}p{0.18\textwidth}
        @{}}
        \hline
        Method
        & Native output
        & Benchmark adaptation
        & Interval construction
        \\
        \hline
        VadCLIP
        & Query-independent anomaly scores
        & The released model and native video preprocessing are freshly
          applied to the copied input videos, then sampled according to the
          archived frame manifests.
        & Contiguous scores above 0.5.
        \\
        LAVAD
        & Query-independent anomaly scores
        & Existing raw score sequences are re-evaluated on the three
          seed-specific archived frame manifests. The same score sequence is
          reused across scenarios sharing the same source video.
        & Contiguous scores above 0.01.
        \\
        Video-LLaVA
        & Offline query-conditioned responses
        & The planner-generated workflow prompt is freshly evaluated on the
          archived timestamp-aligned frames for each seed.
        & Contiguous parsed binary responses.
        \\
        VideoLLM-online
        & Online query-conditioned responses
        & Existing online outputs are re-evaluated under the three
          seed-specific archived manifests using the planner-generated
          workflow prompt.
        & Contiguous parsed binary responses.
        \\
        \hline
    \end{tabular*}
\end{table}

\begin{table}[H]
    \centering
    \caption{
    \textbf{Temporal control on frozen evidence.} Controllers on identical
    frame-level evidence from the three main runs, without additional VLM calls.
    Majority Voting uses $w{=}3$, EMA $\alpha{=}0.5,\theta{=}0.4$, and Hangover
    and \sname{} a 1\,s clearing tolerance. Duration Filter and \sname{} use the
    query-derived activation duration.
    }
    \label{tab:temporal_control_detailed}
    \footnotesize
    \setlength{\tabcolsep}{4pt}
    \renewcommand{\arraystretch}{1.05}
    \begin{tabular*}{\textwidth}{@{\extracolsep{\fill}}lcccccc@{}}
    \hline
    Method & P & R & F1 & Acc
    & FA Ep. $\downarrow$ & Macro FPR $\downarrow$ \\
    \hline
    No Control
    & $0.670 \pm 0.021$ & $0.799 \pm 0.010$ & $0.676 \pm 0.014$
    & $0.810 \pm 0.003$ & $194.0 \pm 10.5$ & $0.225 \pm 0.002$ \\
    Duration Filter
    & $\mathbf{0.761} \pm 0.028$ & $0.714 \pm 0.011$ & $0.675 \pm 0.015$
    & $0.856 \pm 0.006$ & $69.7 \pm 1.2$ & $\mathbf{0.086} \pm 0.004$ \\
    Majority Voting
    & $0.639 \pm 0.009$ & $0.761 \pm 0.007$ & $0.646 \pm 0.004$
    & $0.816 \pm 0.003$ & $77.0 \pm 5.6$ & $0.210 \pm 0.003$ \\
    EMA
    & $0.664 \pm 0.022$ & $0.831 \pm 0.012$ & $0.683 \pm 0.014$
    & $0.810 \pm 0.003$ & $164.7 \pm 7.6$ & $0.241 \pm 0.002$ \\
    Hangover
    & $0.615 \pm 0.014$ & $\mathbf{0.897} \pm 0.006$ & $0.681 \pm 0.010$
    & $0.793 \pm 0.002$ & $86.0 \pm 6.9$ & $0.288 \pm 0.002$ \\
    \sname{} Controller
    & $0.758 \pm 0.026$ & $0.775 \pm 0.008$ & $\mathbf{0.712} \pm 0.013$
    & $\mathbf{0.867} \pm 0.005$ & $\mathbf{66.3} \pm 1.2$
    & $0.102 \pm 0.003$ \\
    \hline
    \end{tabular*}

    \vspace{4pt}

    \begin{tabular*}{\textwidth}{@{\extracolsep{\fill}}lcccccc@{}}
    \hline
    Method & SegRec $\uparrow$ & TTD P90 (s) $\downarrow$
    & R@tIoU$_{0.3}$ $\uparrow$ & Onset MAE (s) $\downarrow$
    & Offset MAE (s) $\downarrow$ & DetRec@3s $\uparrow$ \\
    \hline
    No Control
    & $0.959 \pm 0.020$ & $0.435 \pm 0.093$ & $0.739 \pm 0.005$
    & $7.24 \pm 1.15$ & $4.29 \pm 0.68$ & $0.909 \pm 0.011$ \\
    Duration Filter
    & $0.921 \pm 0.020$ & $2.397 \pm 0.444$ & $0.726 \pm 0.025$
    & $5.15 \pm 0.51$ & $4.76 \pm 0.43$ & $0.830 \pm 0.009$ \\
    Majority Voting
    & $0.874 \pm 0.011$ & $0.565 \pm 0.034$ & $0.698 \pm 0.009$
    & $7.20 \pm 0.39$ & $3.93 \pm 0.27$ & $0.830 \pm 0.000$ \\
    EMA
    & $0.959 \pm 0.020$ & $0.420 \pm 0.082$ & $0.761 \pm 0.022$
    & $6.82 \pm 0.40$ & $3.64 \pm 0.16$ & $0.912 \pm 0.014$ \\
    Hangover
    & $\mathbf{0.962} \pm 0.016$ & $0.363 \pm 0.084$
    & $0.748 \pm 0.005$
    & $6.56 \pm 0.48$ & $3.56 \pm 0.23$
    & $\mathbf{0.925} \pm 0.009$ \\
    \sname{} Controller
    & $0.934 \pm 0.019$ & $2.395 \pm 0.447$
    & $\mathbf{0.764} \pm 0.016$
    & $\mathbf{5.04} \pm 0.35$ & $\mathbf{3.44} \pm 0.13$
    & $0.843 \pm 0.014$ \\
    \hline
    \end{tabular*}
\end{table}

\medskip
\noindent\textbf{Temporal control across evidence sources.}
Applied to every evidence source (Sec.~4.3 of the main paper), the controller does not rescue Direct Prompt (Tables~\ref{tab:supp_evidence_controller} and~\ref{tab:supp_evidence_controller_state}). FA Ep.\ falls from 125.7 to 50.7, but Segment Recall drops from 0.745 to 0.629 and F1 from 0.462 to 0.442, because answers to the full instruction rarely stay positive for $\tau_{\mathrm{on}}$ (State Segment Recall 0.609 to 0.372). On the planned prompt the controller raises F1 from 0.652 to 0.667 but stays below the grounded verifier (0.712, FA Ep.\ 66.3). Temporal control therefore needs frame-verifiable evidence.

\begin{table}[H]
    \centering
    \caption{
    \textbf{Temporal control across evidence sources.} The same controllers on the frozen responses of each evidence source, all 100 scenarios. Duration Filter clears on the first negative and the \sname{} Controller after 1\,s. For Direct Prompt, $\tau_{\mathrm{on}}$ is the duration stated in the query, identical to the planner value in all 300 runs. TTD P90 shortens when detections drop, so read it with DetRec@3s.
    }
    \label{tab:supp_evidence_controller}
    \footnotesize
    \setlength{\tabcolsep}{4.5pt}
    \renewcommand{\arraystretch}{1.05}
    \begin{tabular*}{\textwidth}{@{\extracolsep{\fill}}lcccccc@{}}
    \hline
    Evidence / controller & P & R & F1 & Acc & FA Ep. $\downarrow$ & Macro FPR $\downarrow$ \\
    \hline
    \multicolumn{7}{@{}l}{\emph{Direct Prompt}} \\
    No Control & $0.558 \pm 0.023$ & $0.503 \pm 0.029$ & $0.462 \pm 0.022$ & $0.774 \pm 0.004$ & $125.7 \pm 23.3$ & $0.116 \pm 0.007$ \\
    Duration Filter & $0.487 \pm 0.022$ & $0.434 \pm 0.019$ & $0.413 \pm 0.015$ & $0.782 \pm 0.005$ & $53.3 \pm 8.1$ & $0.058 \pm 0.003$ \\
    \sname{} Controller & $0.493 \pm 0.023$ & $0.470 \pm 0.027$ & $0.442 \pm 0.022$ & $0.794 \pm 0.005$ & $50.7 \pm 7.8$ & $0.064 \pm 0.005$ \\
    \multicolumn{7}{@{}l}{\emph{Workflow Verify}} \\
    No Control & $0.619 \pm 0.015$ & $0.818 \pm 0.010$ & $0.652 \pm 0.008$ & $0.791 \pm 0.001$ & $221.3 \pm 18.1$ & $0.278 \pm 0.003$ \\
    Duration Filter & $0.665 \pm 0.019$ & $0.734 \pm 0.009$ & $0.636 \pm 0.010$ & $0.832 \pm 0.003$ & $103.0 \pm 11.4$ & $0.147 \pm 0.002$ \\
    \sname{} Controller & $0.665 \pm 0.017$ & $0.787 \pm 0.012$ & $0.667 \pm 0.010$ & $0.840 \pm 0.002$ & $97.0 \pm 8.7$ & $0.165 \pm 0.004$ \\
    \multicolumn{7}{@{}l}{\emph{Grounded Verify}} \\
    No Control & $0.670 \pm 0.021$ & $0.799 \pm 0.010$ & $0.676 \pm 0.014$ & $0.810 \pm 0.003$ & $194.0 \pm 10.5$ & $0.225 \pm 0.002$ \\
    Duration Filter & $0.761 \pm 0.028$ & $0.714 \pm 0.011$ & $0.675 \pm 0.015$ & $0.856 \pm 0.006$ & $69.7 \pm 1.2$ & $0.086 \pm 0.004$ \\
    \sname{} Controller & $0.758 \pm 0.026$ & $0.775 \pm 0.008$ & $0.712 \pm 0.013$ & $0.867 \pm 0.005$ & $66.3 \pm 1.2$ & $0.102 \pm 0.003$ \\
    \hline
    \end{tabular*}

    \vspace{4pt}

    \begin{tabular*}{\textwidth}{@{\extracolsep{\fill}}lcccccc@{}}
    \hline
    Evidence / controller & SegRec $\uparrow$ & TTD P90 (s) $\downarrow$ & R@tIoU$_{0.3}$ $\uparrow$ & Onset MAE (s) $\downarrow$ & Offset MAE (s) $\downarrow$ & DetRec@3s $\uparrow$ \\
    \hline
    \multicolumn{7}{@{}l}{\emph{Direct Prompt}} \\
    No Control & $0.745 \pm 0.028$ & $1.834 \pm 0.124$ & $0.462 \pm 0.043$ & $8.45 \pm 0.55$ & $5.71 \pm 0.26$ & $0.642 \pm 0.025$ \\
    Duration Filter & $0.610 \pm 0.029$ & $0.808 \pm 0.149$ & $0.421 \pm 0.052$ & $6.23 \pm 0.63$ & $4.27 \pm 0.10$ & $0.566 \pm 0.025$ \\
    \sname{} Controller & $0.629 \pm 0.029$ & $0.808 \pm 0.149$ & $0.472 \pm 0.047$ & $5.66 \pm 0.11$ & $3.36 \pm 1.17$ & $0.585 \pm 0.025$ \\
    \multicolumn{7}{@{}l}{\emph{Workflow Verify}} \\
    No Control & $0.940 \pm 0.005$ & $0.333 \pm 0.067$ & $0.736 \pm 0.009$ & $6.94 \pm 0.30$ & $4.25 \pm 0.25$ & $0.912 \pm 0.011$ \\
    Duration Filter & $0.881 \pm 0.014$ & $1.447 \pm 0.104$ & $0.682 \pm 0.005$ & $5.79 \pm 0.70$ & $4.41 \pm 0.27$ & $0.805 \pm 0.022$ \\
    \sname{} Controller & $0.896 \pm 0.019$ & $1.447 \pm 0.104$ & $0.730 \pm 0.024$ & $5.10 \pm 0.21$ & $3.95 \pm 0.28$ & $0.821 \pm 0.025$ \\
    \multicolumn{7}{@{}l}{\emph{Grounded Verify}} \\
    No Control & $0.959 \pm 0.020$ & $0.435 \pm 0.093$ & $0.739 \pm 0.005$ & $7.24 \pm 1.15$ & $4.29 \pm 0.68$ & $0.909 \pm 0.011$ \\
    Duration Filter & $0.921 \pm 0.020$ & $2.397 \pm 0.444$ & $0.726 \pm 0.025$ & $5.15 \pm 0.51$ & $4.76 \pm 0.43$ & $0.830 \pm 0.009$ \\
    \sname{} Controller & $0.934 \pm 0.019$ & $2.395 \pm 0.447$ & $0.764 \pm 0.016$ & $5.04 \pm 0.35$ & $3.44 \pm 0.13$ & $0.843 \pm 0.014$ \\
    \hline
    \end{tabular*}
\end{table}

\begin{table}[H]
    \centering
    \caption{
    \textbf{Temporal control across evidence sources, State queries.} Table~\ref{tab:supp_evidence_controller} restricted to the 50 State scenarios. Event queries are omitted because all controllers leave them unchanged.
    }
    \label{tab:supp_evidence_controller_state}
    \footnotesize
    \setlength{\tabcolsep}{4.5pt}
    \renewcommand{\arraystretch}{1.05}
    \begin{tabular*}{\textwidth}{@{\extracolsep{\fill}}lccccccc@{}}
    \hline
    Evidence / controller & R & F1 & FA Ep. $\downarrow$ & Macro FPR $\downarrow$ & SegRec $\uparrow$ & R@tIoU$_{0.3}$ $\uparrow$ & DetRec@3s $\uparrow$ \\
    \hline
    \multicolumn{8}{@{}l}{\emph{Direct Prompt}} \\
    No Control & $0.344 \pm 0.035$ & $0.310 \pm 0.032$ & $77.7 \pm 17.2$ & $0.147 \pm 0.009$ & $0.609 \pm 0.044$ & $0.282 \pm 0.029$ & $0.417 \pm 0.048$ \\
    Duration Filter & $0.206 \pm 0.016$ & $0.212 \pm 0.016$ & $5.3 \pm 2.3$ & $0.030 \pm 0.002$ & $0.333 \pm 0.029$ & $0.199 \pm 0.040$ & $0.263 \pm 0.029$ \\
    \sname{} Controller & $0.278 \pm 0.035$ & $0.271 \pm 0.031$ & $2.7 \pm 1.2$ & $0.042 \pm 0.005$ & $0.372 \pm 0.029$ & $0.301 \pm 0.029$ & $0.301 \pm 0.029$ \\
    \multicolumn{8}{@{}l}{\emph{Workflow Verify}} \\
    No Control & $0.857 \pm 0.005$ & $0.624 \pm 0.001$ & $132.0 \pm 8.7$ & $0.427 \pm 0.001$ & $0.987 \pm 0.011$ & $0.712 \pm 0.019$ & $0.949 \pm 0.011$ \\
    Duration Filter & $0.690 \pm 0.003$ & $0.593 \pm 0.008$ & $13.7 \pm 2.1$ & $0.166 \pm 0.007$ & $0.865 \pm 0.019$ & $0.603 \pm 0.011$ & $0.731 \pm 0.019$ \\
    \sname{} Controller & $0.796 \pm 0.009$ & $0.654 \pm 0.006$ & $7.7 \pm 1.2$ & $0.201 \pm 0.003$ & $0.897 \pm 0.022$ & $0.699 \pm 0.029$ & $0.763 \pm 0.022$ \\
    \multicolumn{8}{@{}l}{\emph{Grounded Verify}} \\
    No Control & $0.862 \pm 0.005$ & $0.642 \pm 0.003$ & $135.7 \pm 9.6$ & $0.393 \pm 0.004$ & $1.000 \pm 0.000$ & $0.731 \pm 0.019$ & $0.955 \pm 0.011$ \\
    Duration Filter & $0.691 \pm 0.004$ & $0.641 \pm 0.002$ & $11.3 \pm 1.2$ & $0.116 \pm 0.007$ & $0.923 \pm 0.000$ & $0.705 \pm 0.029$ & $0.795 \pm 0.022$ \\
    \sname{} Controller & $0.814 \pm 0.011$ & $0.714 \pm 0.008$ & $8.0 \pm 0.0$ & $0.146 \pm 0.007$ & $0.949 \pm 0.011$ & $0.782 \pm 0.029$ & $0.821 \pm 0.029$ \\
    \hline
    \end{tabular*}
\end{table}

\medskip
\noindent\textbf{Roles of activation and clearing.}
Event queries have $\tau_{\mathrm{on}}=0$, so every difference between the controllers arises in State queries (Table~\ref{tab:supp_fa_event_state}), where the activation threshold removes most false alerts (135.7 to 11.3), 97\% of the overall reduction. Clearing instead prevents fragmentation (Table~\ref{tab:supp_fragmentation}). Clearing on the first negative re-arms the $\tau_{\mathrm{on}}$ wait, so the Duration Filter splits detected State intervals into 1.31 pieces and lowers State Recall from 0.862 to 0.691. With $\tau_{\mathrm{off}}=1$\,s, pieces fall to 1.05, coverage after detection rises to 0.938, and State Recall recovers to 0.814 while FA Ep.\ drops to 8.0. Workflow Verify evidence shows the same pattern (2.93, 1.27, and 1.06 pieces).

\begin{table}[H]
    \centering
    \caption{
    \textbf{False-alert episodes by query type.} Grounded Verify evidence under each controller. Event values are identical because $\tau_{\mathrm{on}}=0$.
    }
    \label{tab:supp_fa_event_state}
    \footnotesize
    \setlength{\tabcolsep}{10pt}
    \renewcommand{\arraystretch}{1.05}
    \begin{tabular}{lccc}
    \hline
    Controller & Event & State & All \\
    \hline
    No Control & $58.3 \pm 1.2$ & $135.7 \pm 9.6$ & $194.0 \pm 10.5$ \\
    Duration Filter & $58.3 \pm 1.2$ & $11.3 \pm 1.2$ & $69.7 \pm 1.2$ \\
    \sname{} Controller & $58.3 \pm 1.2$ & $8.0 \pm 0.0$ & $66.3 \pm 1.2$ \\
    \hline
    \end{tabular}
\end{table}

\begin{table}[H]
    \centering
    \caption{
    \textbf{Alert fragmentation within State ground-truth intervals.} Pieces, Split, Extra, and Cov.\ are defined in Sec.~\ref{sec:benchmark_evaluation_documentation}. The lower block reports State-only metrics.
    }
    \label{tab:supp_fragmentation}
    \footnotesize
    \setlength{\tabcolsep}{5pt}
    \renewcommand{\arraystretch}{1.05}
    \begin{tabular*}{\textwidth}{@{\extracolsep{\fill}}lcccc@{}}
    \hline
    Evidence / controller & Pieces $\downarrow$ & Split $\downarrow$ & Extra $\downarrow$ & Cov.\ $\uparrow$ \\
    \hline
    \multicolumn{5}{@{}l}{\emph{Grounded Verify}} \\
    No Control & $3.26 \pm 0.17$ & $0.385 \pm 0.058$ & $117.3 \pm 8.6$ & $0.873 \pm 0.002$ \\
    Duration Filter & $1.31 \pm 0.04$ & $0.194 \pm 0.032$ & $14.7 \pm 2.1$ & $0.801 \pm 0.009$ \\
    \sname{} Controller & $1.05 \pm 0.01$ & $0.054 \pm 0.011$ & $2.7 \pm 0.6$ & $0.938 \pm 0.006$ \\
    \multicolumn{5}{@{}l}{\emph{Workflow Verify}} \\
    No Control & $2.93 \pm 0.13$ & $0.331 \pm 0.020$ & $99.0 \pm 6.6$ & $0.884 \pm 0.007$ \\
    Duration Filter & $1.27 \pm 0.05$ & $0.178 \pm 0.020$ & $12.3 \pm 2.3$ & $0.840 \pm 0.026$ \\
    \sname{} Controller & $1.06 \pm 0.02$ & $0.036 \pm 0.013$ & $3.0 \pm 1.0$ & $0.945 \pm 0.013$ \\
    \hline
    \end{tabular*}

    \vspace{4pt}

    \begin{tabular*}{\textwidth}{@{\extracolsep{\fill}}lccccc@{}}
    \hline
    Evidence / controller & R $\uparrow$ & F1 $\uparrow$ & SegRec $\uparrow$ & R@tIoU$_{0.3}$ $\uparrow$ & FA Ep.\ $\downarrow$ \\
    \hline
    \multicolumn{6}{@{}l}{\emph{Grounded Verify}} \\
    No Control & $0.862 \pm 0.005$ & $0.642 \pm 0.003$ & $1.000 \pm 0.000$ & $0.731 \pm 0.019$ & $135.7 \pm 9.6$ \\
    Duration Filter & $0.691 \pm 0.004$ & $0.641 \pm 0.002$ & $0.923 \pm 0.000$ & $0.705 \pm 0.029$ & $11.3 \pm 1.2$ \\
    \sname{} Controller & $0.814 \pm 0.011$ & $0.714 \pm 0.008$ & $0.949 \pm 0.011$ & $0.782 \pm 0.029$ & $8.0 \pm 0.0$ \\
    \multicolumn{6}{@{}l}{\emph{Workflow Verify}} \\
    No Control & $0.857 \pm 0.005$ & $0.624 \pm 0.001$ & $0.987 \pm 0.011$ & $0.712 \pm 0.019$ & $132.0 \pm 8.7$ \\
    Duration Filter & $0.690 \pm 0.003$ & $0.593 \pm 0.008$ & $0.865 \pm 0.019$ & $0.603 \pm 0.011$ & $13.7 \pm 2.1$ \\
    \sname{} Controller & $0.796 \pm 0.009$ & $0.654 \pm 0.006$ & $0.897 \pm 0.022$ & $0.699 \pm 0.029$ & $7.7 \pm 1.2$ \\
    \hline
    \end{tabular*}
\end{table}

\medskip
\noindent\textbf{Sensitivity to $\tau_{\mathrm{off}}$ and the gap threshold.}
Both defaults were fixed before evaluation (Sec.~3.4 of the main paper). Any $\tau_{\mathrm{off}}$ from 0.5 to 5\,s gives F1 0.702--0.712 against 0.675 at $\tau_{\mathrm{off}}=0$, and longer tolerances trade Macro FPR (0.095 to 0.143) for fewer false-alert episodes (67.0 to 61.0) (Table~\ref{tab:supp_tauoff_sensitivity}). Of the 41,887 inter-observation gaps, the median is 0.30\,s and the maximum 1.60\,s, so the 2.0\,s reset never fires and any threshold above this maximum gives identical results (Table~\ref{tab:supp_gap_sensitivity}). Lowering it to 1.0\,s fires 1,579 resets on ordinary gaps and lowers F1 to 0.669.

\begin{table}[H]
    \centering
    \caption{
    \textbf{Sensitivity to the clearing tolerance $\tau_{\mathrm{off}}$.} Grounded Verify evidence with the instruction-derived $\tau_{\mathrm{on}}$. $\tau_{\mathrm{off}}=0$ equals the Duration Filter. FA/neg.\,h is false-alert episodes per negative hour.
    }
    \label{tab:supp_tauoff_sensitivity}
    \footnotesize
    \setlength{\tabcolsep}{4.5pt}
    \renewcommand{\arraystretch}{1.05}
    \begin{tabular*}{\textwidth}{@{\extracolsep{\fill}}lcccccc@{}}
    \hline
    $\tau_{\mathrm{off}}$ (s) & P & R & F1 & Acc & FA Ep. $\downarrow$ & Macro FPR $\downarrow$ \\
    \hline
    0 (Duration Filter) & $0.761 \pm 0.028$ & $0.714 \pm 0.011$ & $0.675 \pm 0.015$ & $0.856 \pm 0.006$ & $69.7 \pm 1.2$ & $0.086 \pm 0.004$ \\
    0.5 & $0.764 \pm 0.026$ & $0.764 \pm 0.008$ & $0.708 \pm 0.013$ & $0.869 \pm 0.005$ & $67.0 \pm 1.0$ & $0.095 \pm 0.003$ \\
    1 (default) & $0.758 \pm 0.026$ & $0.775 \pm 0.008$ & $0.712 \pm 0.013$ & $0.867 \pm 0.005$ & $66.3 \pm 1.2$ & $0.102 \pm 0.003$ \\
    2 & $0.749 \pm 0.025$ & $0.784 \pm 0.008$ & $0.710 \pm 0.012$ & $0.862 \pm 0.004$ & $65.0 \pm 1.7$ & $0.115 \pm 0.004$ \\
    3 & $0.736 \pm 0.026$ & $0.795 \pm 0.008$ & $0.709 \pm 0.014$ & $0.855 \pm 0.005$ & $62.7 \pm 1.2$ & $0.130 \pm 0.004$ \\
    5 & $0.724 \pm 0.027$ & $0.798 \pm 0.007$ & $0.702 \pm 0.014$ & $0.847 \pm 0.006$ & $61.0 \pm 2.0$ & $0.143 \pm 0.005$ \\
    \hline
    \end{tabular*}

    \vspace{4pt}

    \begin{tabular*}{\textwidth}{@{\extracolsep{\fill}}lcccc@{}}
    \hline
    $\tau_{\mathrm{off}}$ (s) & SegRec $\uparrow$ & R@tIoU$_{0.3}$ $\uparrow$ & DetRec@3s $\uparrow$ & FA/neg.\,h $\downarrow$ \\
    \hline
    0 (Duration Filter) & $0.921 \pm 0.020$ & $0.726 \pm 0.025$ & $0.830 \pm 0.009$ & $57.08 \pm 0.96$ \\
    0.5 & $0.931 \pm 0.020$ & $0.752 \pm 0.014$ & $0.840 \pm 0.009$ & $54.89 \pm 0.84$ \\
    1 (default) & $0.934 \pm 0.019$ & $0.764 \pm 0.016$ & $0.843 \pm 0.014$ & $54.34 \pm 0.96$ \\
    2 & $0.940 \pm 0.020$ & $0.774 \pm 0.016$ & $0.849 \pm 0.009$ & $53.25 \pm 1.43$ \\
    3 & $0.940 \pm 0.020$ & $0.774 \pm 0.016$ & $0.849 \pm 0.009$ & $51.34 \pm 0.96$ \\
    5 & $0.940 \pm 0.020$ & $0.758 \pm 0.020$ & $0.849 \pm 0.009$ & $49.98 \pm 1.65$ \\
    \hline
    \end{tabular*}
\end{table}

\begin{table}[H]
    \centering
    \caption{
    \textbf{Sensitivity to the long-gap reset threshold.} \sname{} controller on Grounded Verify evidence. Resets are totals over three runs.
    }
    \label{tab:supp_gap_sensitivity}
    \footnotesize
    \setlength{\tabcolsep}{4.5pt}
    \renewcommand{\arraystretch}{1.05}
    \begin{tabular*}{\textwidth}{@{\extracolsep{\fill}}lcccccc@{}}
    \hline
    Threshold (s) & Resets & P & R & F1 & FA Ep. $\downarrow$ & Macro FPR $\downarrow$ \\
    \hline
    1.0 & 1,579 & $0.714 \pm 0.031$ & $0.730 \pm 0.007$ & $0.669 \pm 0.015$ & $65.7 \pm 0.6$ & $0.096 \pm 0.003$ \\
    1.5 & 43 & $0.759 \pm 0.025$ & $0.775 \pm 0.008$ & $0.712 \pm 0.013$ & $66.3 \pm 1.2$ & $0.100 \pm 0.002$ \\
    2.0 (default) & 0 & $0.758 \pm 0.026$ & $0.775 \pm 0.008$ & $0.712 \pm 0.013$ & $66.3 \pm 1.2$ & $0.102 \pm 0.003$ \\
    3.0 & 0 & $0.758 \pm 0.026$ & $0.775 \pm 0.008$ & $0.712 \pm 0.013$ & $66.3 \pm 1.2$ & $0.102 \pm 0.003$ \\
    none & 0 & $0.758 \pm 0.026$ & $0.775 \pm 0.008$ & $0.712 \pm 0.013$ & $66.3 \pm 1.2$ & $0.102 \pm 0.003$ \\
    \hline
    \end{tabular*}

    \vspace{4pt}

    \begin{tabular*}{\textwidth}{@{\extracolsep{\fill}}lccc@{}}
    \hline
    Threshold (s) & SegRec $\uparrow$ & R@tIoU$_{0.3}$ $\uparrow$ & TTD P90 (s) $\downarrow$ \\
    \hline
    1.0 & $0.890 \pm 0.024$ & $0.720 \pm 0.022$ & $2.507 \pm 0.484$ \\
    1.5 & $0.934 \pm 0.019$ & $0.764 \pm 0.016$ & $2.409 \pm 0.465$ \\
    2.0 (default) & $0.934 \pm 0.019$ & $0.764 \pm 0.016$ & $2.395 \pm 0.447$ \\
    3.0 & $0.934 \pm 0.019$ & $0.764 \pm 0.016$ & $2.395 \pm 0.447$ \\
    none & $0.934 \pm 0.019$ & $0.764 \pm 0.016$ & $2.395 \pm 0.447$ \\
    \hline
    \end{tabular*}
\end{table}

\begin{figure}[H]
    \centering
    \includegraphics[width=\textwidth]{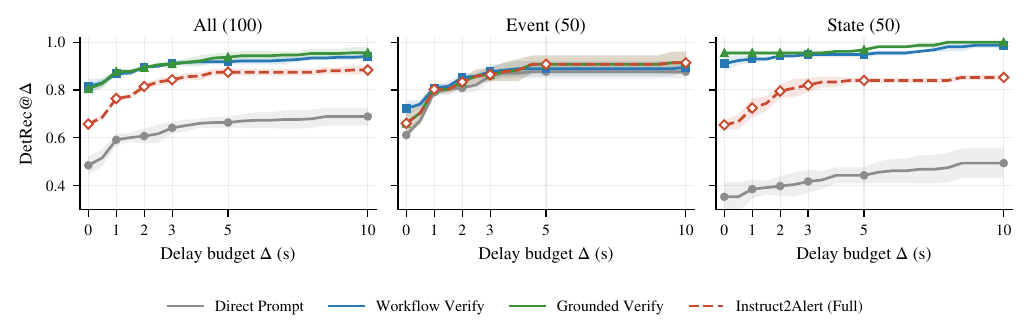}
    \caption{
    \textbf{Detection recall under a delay budget.} DetRec@$\Delta$ for $\Delta$ from 0 to 10\,s. \sname{} uses Grounded Verify evidence with its controller, and the other methods are uncontrolled. Bands show one standard deviation over three runs.
    }
    \label{fig:supp_detrec_delta}
\end{figure}

\medskip
\noindent\textbf{Detection delay.}
Delay is confined to State queries (Sec.~4.5 of the main paper), since Event queries have $\tau_{\mathrm{on}}=0$. State onsets already include the instructed duration, so measured delay is delay beyond the instruction. Of 156 State intervals over three runs, \sname{} detects 148: 102 (68.9\%) with no added delay, 29 within one $\tau_{\mathrm{on}}$, and 17 later (Table~\ref{tab:supp_delay_decomposition}), mostly long intervals in seven scenarios (Table~\ref{tab:supp_delay_cases}). Grounded Verify's near-zero delay is not a fair reference. Of the State intervals it covers at onset, 92.6\% were already under alert, a median 5.1\,s (1.12\,$\tau_{\mathrm{on}}$) early, which is also why its State Macro FPR is 0.393 against 0.146. At $\Delta=3$\,s \sname{} detects 0.821 of State intervals, and 0.853 at $\Delta=10$\,s (Fig.~\ref{fig:supp_detrec_delta}).

\begin{table}[H]
    \centering
    \caption{
    \textbf{Detection delay of State ground-truth intervals.} Delay is measured from the duration-shifted onset, and the added delay $\delta$ is the \sname{} delay minus the No Control delay for the same interval on Grounded Verify evidence. Total pools the three runs, and Share is relative to the intervals \sname{} detects. The lower block gives the \sname{} delay distribution in seconds.
    }
    \label{tab:supp_delay_decomposition}
    \footnotesize
    \setlength{\tabcolsep}{8pt}
    \renewcommand{\arraystretch}{1.05}
    \begin{tabular}{lccc}
    \hline
    State intervals & Per run & Total & Share \\
    \hline
    Sampled State ground-truth intervals & $52.0 \pm 0.0$ & 156 & \\
    Detected by Grounded Verify (No Control) & $52.0 \pm 0.0$ & 156 & \\
    Detected by \sname{} (Full) & $49.3 \pm 0.6$ & 148 & \\
    \quad alert active at the annotated onset (no added delay) & $34.0 \pm 1.0$ & 102 & 68.9\% \\
    \quad added delay $0 < \delta \leq \tau_{\mathrm{on}}$ & $9.7 \pm 0.6$ & 29 & 19.6\% \\
    \quad added delay $\delta > \tau_{\mathrm{on}}$ & $5.7 \pm 0.6$ & 17 & 11.5\% \\
    Missed by \sname{} (Full), detected without control & $2.7 \pm 0.6$ & 8 & \\
    \hline
    \end{tabular}

    \vspace{4pt}

    \begin{tabular}{lcc}
    \hline
    \sname{} delay (s) & Per run & Pooled \\
    \hline
    Median & $0.00 \pm 0.00$ & 0.00 \\
    Mean & $4.25 \pm 1.03$ & 4.25 \\
    P90 & $9.14 \pm 4.82$ & 9.37 \\
    Maximum & $82.73 \pm 3.78$ & 87.10 \\
    \hline
    \end{tabular}
\end{table}

\begin{table}[H]
    \centering
    \caption{
    \textbf{State intervals detected later than $\tau_{\mathrm{on}}$ or missed.} Intervals whose added delay exceeds $\tau_{\mathrm{on}}$ in at least one run, or that \sname{} misses while No Control detects them. Length is after the duration shift. Delays are for seeds 2027, 2028, and 2029.
    }
    \label{tab:supp_delay_cases}
    \footnotesize
    \setlength{\tabcolsep}{3.5pt}
    \renewcommand{\arraystretch}{1.05}
    \begin{tabular}{
        >{\raggedright\arraybackslash}p{0.03\textwidth}
        >{\raggedright\arraybackslash}p{0.29\textwidth}
        >{\raggedright\arraybackslash}p{0.04\textwidth}
        >{\raggedright\arraybackslash}p{0.07\textwidth}
        >{\raggedright\arraybackslash}p{0.19\textwidth}
        >{\raggedright\arraybackslash}p{0.28\textwidth}}
    \hline
    ID & Scenario query & $\tau_{\mathrm{on}}$ (s) & Length (s) & Delay (s) per run & Observed cause \\
    \hline
    14 & A person remains down on the road for more than 3 seconds & 3 & 95.4 & 80.7 / 87.1 / 80.4 & intermittent negatives within a long interval reset the activation timer \\
    36 & A uniformed officer remains visible inside the cell for more than 15 seconds & 15 & 157.7 & 79.0 / 57.9 / missed & intermittent negatives within a long interval reset the activation timer \\
    49 & Four or more people remain gathered in the same area for more than 20 seconds & 20 & 117.1 & 30.4 / 8.1 / 8.2 & intermittent negatives within a long interval (one run) \\
    55 & At least 10 people remain on the roadway for more than 10 seconds & 10 & 35.5 & 22.6 / 18.2 / 21.9 & verifier onset 7--8\,s late, then timer resets \\
    35 & A fight continues for more than 3 seconds & 3 & 35.6 & 16.7 / 16.6 / 16.8 & verifier onset 5\,s late, then timer resets \\
    84 & An electric scooter remains in motion on the sidewalk for more than 5 seconds & 5 & 15.3 & 13.6 / 13.7 / 12.1 & intermittent negatives reset the activation timer \\
    15 & A person remains down on the ground for more than 3 seconds & 3 & 45.8 & 2.5 / 3.4 / 3.3 & added delay just above $\tau_{\mathrm{on}}$ \\
    83 & A person remains within 1 meter of the partially open sliding metal door on the right side of the image for more than 5 seconds & 5 & 6.9 & missed / missed / missed & negatives within a short interval \\
    26 & A person remains down on the ground for more than 5 seconds & 5 & 1.0 & missed / missed / 0.0 & condition outlasts $\tau_{\mathrm{on}}$ by under 2\,s \\
    7 & A person lingers around a vehicle for more than 3 seconds & 3 & 1.0 & 0.0 / missed / missed & condition outlasts $\tau_{\mathrm{on}}$ by under 2\,s (second interval) \\
    \hline
    \end{tabular}
\end{table}

\begin{table}[H]
    \centering
    \caption{
    \textbf{Runtime and sampling cadence.} Qwen3-VL-8B configuration over
    three runs. Module latencies are conditional on invocation and not
    additive. Per-run mean, P90, and P99 gaps average 0.675, 0.756, and
    0.82\,s. Pooled over all 41,887 gaps, the median is 0.30\,s, the P99
    1.28\,s, and the maximum 1.60\,s.
    }
    \label{tab:runtime_breakdown_appendix}
    \small
    \setlength{\tabcolsep}{5pt}
    \renewcommand{\arraystretch}{1.05}
    \begin{tabular}{lrrrr}
        \hline
        Component or property
        & Invocation
        & Total $N$
        & Mean
        & P90
        \\
        \hline

        Workflow planning
        & per scenario
        & 300
        & $8.677 \pm 0.007$ s
        & $9.640 \pm 0.014$ s
        \\

        Person detection
        & activated frame
        & 30,250
        & $7.95 \pm 0.04$ ms
        & $8.53 \pm 0.06$ ms
        \\

        Object detection
        & activated frame
        & 9,180
        & $31.83 \pm 0.32$ ms
        & $42.24 \pm 0.38$ ms
        \\

        Pose estimation
        & activated frame
        & 21,484
        & $13.91 \pm 0.04$ ms
        & $35.88 \pm 0.13$ ms
        \\

        Depth estimation
        & activated frame
        & 21,055
        & $38.18 \pm 0.32$ ms
        & $68.67 \pm 0.24$ ms
        \\

        VLM verification
        & verifier call
        & 42,656
        & $367.36 \pm 0.53$ ms
        & $736.84 \pm 2.16$ ms
        \\

        Full executor
        & sampled frame
        & 42,187
        & $425.93 \pm 0.62$ ms
        & $821.37 \pm 4.86$ ms
        \\

        Realized unique-frame cadence
        & scenario-run
        & 300
        & $1.97 \pm 1.24$ Hz
        & $4.09$ Hz
        \\

        Inter-observation gap
        & frame gap
        & --
        & $0.675$ s
        & $0.756$ s
        \\
        \hline
    \end{tabular}
\end{table}

\section{Planner Design and Reliability}
\label{sec:planner_design}
\label{sec:planner_design_reliability}

\begin{table}[H]
    \centering
    \caption{
    \textbf{Planner instruction families.} Frame-verifiable conditions and
    grounding cues per family. Pose and Depth are optional auxiliary cues.
    }
    \label{tab:planner_families}
    \small
    \setlength{\tabcolsep}{4pt}
    \renewcommand{\arraystretch}{1.05}
    \begin{tabular}{
        p{0.25\textwidth}
        p{0.40\textwidth}
        p{0.30\textwidth}}
        \hline
        Instruction family
        & Frame-verifiable conditions
        & Grounding cues
        \\
        \hline

        Human posture and state
        &
        Lying, falling, collapsed, trapped, pinned, or other abnormal
        body configurations.
        &
        Person ROI, pose keypoints, body orientation, and Depth.
        \\

        Restricted-area interaction
        &
        Presence in a zone, road, lane, machine area, or entrance, and
        crossing, climbing, or straddling a barrier.
        &
        Person/object boxes, ROI, Pose, and Depth.
        \\

        Proximity and loitering
        &
        Proximity, lingering, contact, grappling, pushing, or other
        multi-target interactions.
        &
        Target association, tracking, multiple ROIs, Pose, and Depth.
        \\

        Vehicle and traffic behavior
        &
        Unsafe lane position, pedestrian--vehicle interaction, stopping,
        violation, or other traffic states.
        &
        Person/vehicle detection, tracking, ROI, and Depth.
        \\

        Object or structural hazard
        &
        Fire, smoke, debris, open states, severe tilt, deformation,
        collapse, displacement, or structural damage.
        &
        Open-vocabulary detection, ROI, and Depth.
        \\

        Compliance, count, and absence
        &
        Missing protective equipment, explicit absence, visible counts,
        or other compliance conditions.
        &
        Detection counts, ROI evidence, and negation-aware prompts.
        \\
        \hline
    \end{tabular}
\end{table}

\begin{table}[H]
    \centering
    \caption{
    \textbf{Planner operational validity and cross-run stability.} Structural
    checks and exact field-level agreement over three Qwen-based runs of 100
    scenarios. These checks do not establish semantic correctness.
    }
    \label{tab:planner_reliability}
    \small
    \setlength{\tabcolsep}{5pt}
    \renewcommand{\arraystretch}{1.05}
    \begin{tabular}{
        p{0.28\textwidth}
        p{0.10\textwidth}
        p{0.22\textwidth}
        p{0.18\textwidth}}
        \hline
        Operational audit & Result
        & Workflow field & Three-run agreement \\
        \hline
        Parseable JSON with nonempty rules
        & 300/300
        & Main target
        & 100/100
        \\
        Successful end-to-end execution
        & 300/300
        & Other targets
        & 99/100
        \\
        Query-duration agreement
        & 300/300
        & Auxiliary modules
        & 99/100
        \\
        &
        & Visual condition
        & 98/100
        \\
        &
        & Verification prompt
        & 94/100
        \\
        &
        & Grounding hint
        & 84/100
        \\
        \hline
    \end{tabular}
\end{table}

Consistency does not imply semantic correctness. Targeted inspection found
nine unrelated rewrites across the three runs in scenarios 63, 68, and 70,
where falling materials, a vehicle collision, and a falling forklift load
became fire- or explosion-related queries. These failures were stable across
runs and reflect missing event types in the planner vocabulary. The count is a
lower bound, since weaker transformations were not annotated and no gold
workflows exist.

\section{Workflow Specification and Execution}
\label{sec:workflow_specification}

Each planner output is a structured workflow consumed by the executor
(Table~\ref{tab:workflow_specification}). Verification prompts define
frame-level conditions, and temporal constraints are separate alert
parameters. Grounding hints are appended only when grounding succeeds. Valid
workflows run without manual correction, and generation failures remain in the
denominators as misses.

\begin{table}[H]
    \centering
    \caption{
    \textbf{Structured workflow schema.}
    Each field of the workflow and how the executor interprets~it.
    }
    \label{tab:workflow_specification}
    \small
    \setlength{\tabcolsep}{4pt}
    \renewcommand{\arraystretch}{1.05}
    \begin{tabular}{
        p{0.35\textwidth}
        p{0.12\textwidth}
        p{0.43\textwidth}}
        \hline
        Workflow field
        & Type
        & Executor interpretation
        \\
        \hline

        \texttt{targets.main}
        &
        String
        &
        Primary entity evaluated. Exactly one per scenario.
        \\

        \texttt{targets.other\_targets}
        &
        List[String]
        &
        Contextual entities used for association, relation verification,
        ROI construction, and open-vocabulary detection.
        \\

        \texttt{additional\_modules}
        &
        List[String]
        &
        Selects optional \texttt{Pose} and/or \texttt{Depth}. Their outputs
        provide auxiliary evidence but do not independently determine the
        rule result.
        \\

        \texttt{alert\_rules}
        &
        List[Rule]
        &
        One or more independently executable verification and monitoring
        rules.
        \\

        \texttt{condition}
        &
        String
        &
        Snake-case metadata summarizing the frame-level visual condition.
        \\

        \texttt{parameters.duration\_sec}
        &
        Float
        &
        Query-derived activation duration. Zero yields a current-frame
        decision, and positive values invoke duration-aware control.
        \\

        \texttt{parameters.distance\_m}
        &
        Float or null
        &
        Explicit proximity requirement from the query. Relative depth
        provides spatial context but not calibrated metric distance.
        \\

        \texttt{verification\_prompt.system}
        &
        String
        &
        Defines the VLM as a frame-level visual verifier.
        \\

        \texttt{verification\_prompt.instruction}
        &
        String
        &
        Constrains the output to binary \texttt{Yes}/\texttt{No}.
        \\

        \texttt{verification\_prompt.query}
        &
        String
        &
        Single-frame question evaluated at each sampled timestamp, with
        temporal wording removed.
        \\

        \texttt{od\_hit\_supplement}
        &
        String or null
        &
        Detection-conditioned grounding text describing posture, contact,
        appearance, or spatial cues. Appended only when grounding succeeds.
        \\
        \hline
    \end{tabular}
\end{table}

\begin{figure}[H]
    \centering
    \includegraphics[width=\textwidth]{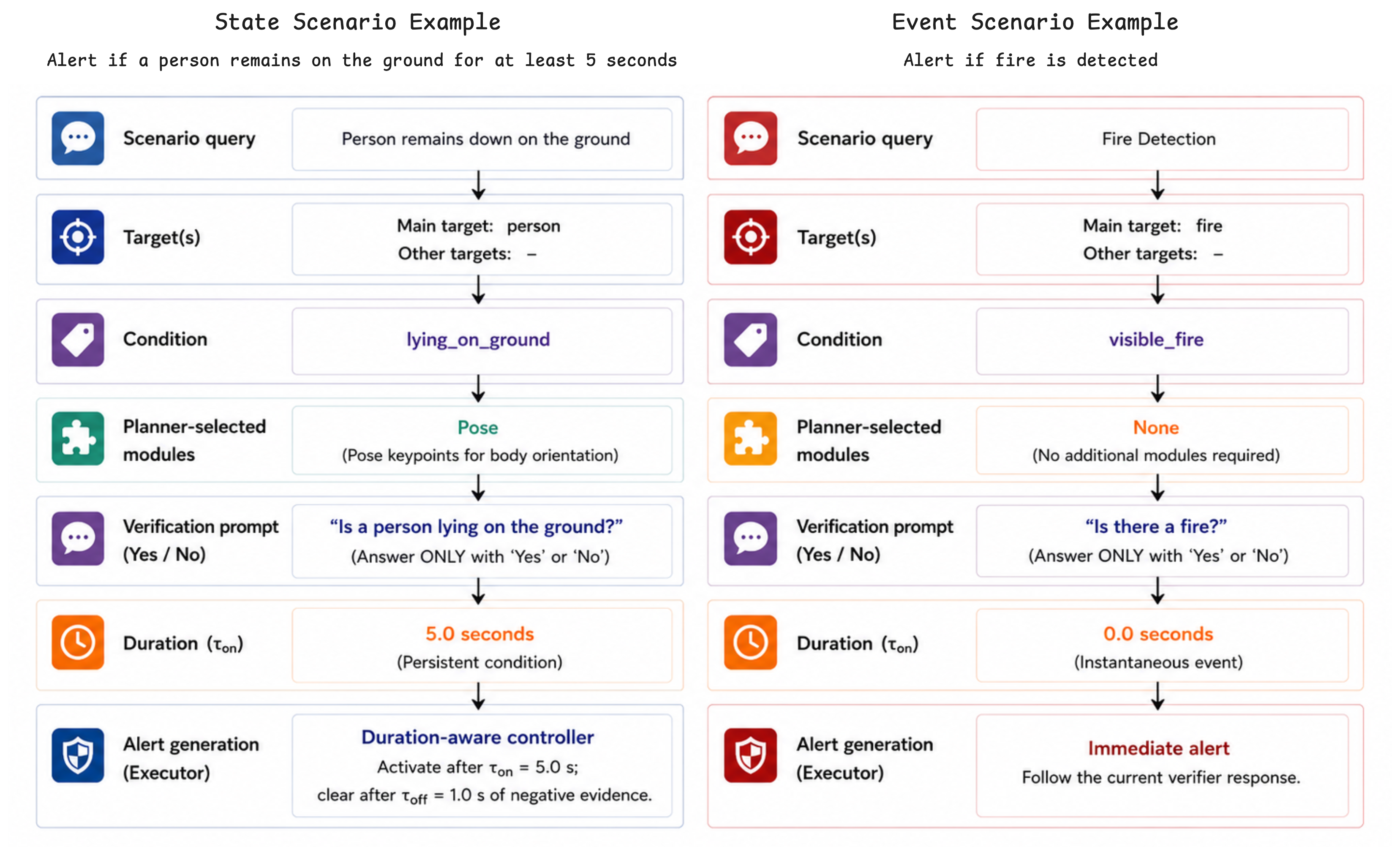}
    \caption{
    \textbf{Generated workflow examples.} Unedited planner output for one
    State and one Event scenario.
    }
    \label{fig:generated_workflow_examples}
\end{figure}

\section{Implementation and Inference Configuration}
\label{sec:implementation_configuration}

\begin{table}[H]
    \centering
    \caption{
    \textbf{Inference configuration.} Settings for the main Qwen3-VL-8B
    configuration.
    }
    \label{tab:inference_configuration}
    \small
    \setlength{\tabcolsep}{5pt}
    \renewcommand{\arraystretch}{1.05}
    \begin{tabular}{
        p{0.18\textwidth}
        p{0.18\textwidth}
        p{0.57\textwidth}}
        \hline
        Component & Setting & Configuration \\
        \hline

        Planner and verifier
        &
        Backbone
        &
        Both use the same Qwen3-VL-8B-Instruct checkpoint with
        task-specific prompts and decoding configurations.
        \\

        Planner
        &
        Generation
        &
        Temperature 0.1 and at most 1,024 output tokens. The three main
        trials use experiment seeds 2027, 2028, and 2029, and generated
        workflows are evaluated without scenario-specific manual correction.
        \\

        Frame verifier
        &
        Generation and parsing
        &
        Temperature 0.1 and at most 8 output tokens. A leading
        \texttt{Yes} maps to positive evidence and a leading
        \texttt{No} maps to negative evidence. Other responses are
        logged as parsing errors and treated as negative evidence.
        \\

        Visual input
        &
        Frame composition
        &
        One full-scene frame is always supplied. When available, detected
        target ROI crops and workflow-derived grounding hints are appended.
        Otherwise the verifier follows the full-frame verification path.
        \\

        Grounding modules
        &
        Checkpoints
        &
        \texttt{yolo11l.pt} for person detection,
        \texttt{omdet-turbo-swin-tiny-hf} for open-vocabulary
        object detection, \texttt{yolo11l-pose.pt} for pose estimation,
        and \texttt{Depth-Anything-V2-Small-hf} for relative depth.
        Pose and Depth are invoked only when selected by the generated
        workflow.
        \\

        Frame sampling
        &
        Scheduling
        &
        Wall-clock-aware frame skipping with a maximum read rate of
        10 Hz. Across the 300 scenario-runs from the three main trials,
        the realized unique-frame cadence is $1.97 \pm 1.24$ Hz, with
        median 1.24 Hz and P10/P90 values of 1.04/4.09 Hz.
        The per-run P99 inter-observation gap averages 0.82\,s. Pooled over
        all 41,887 gaps it is 1.28\,s, and the maximum observed gap is
        1.60\,s.
        \\

        Temporal control
        &
        Alert thresholds
        &
        Query-derived
        $\tau_{\mathrm{on}}=\texttt{duration\_sec}$ and fixed
        $\tau_{\mathrm{off}}=1.0$\,s for positive-duration rules,
        fixed prior to evaluation. Zero-duration rules follow the current
        verifier response. A long-gap reset safeguard is defined for
        observation gaps exceeding 2.0 s, and no such reset was triggered in
        the main runs.
        \\
        \hline
    \end{tabular}
\end{table}

\section{Failure Analysis}
\label{app:failure_analysis}

\begin{table}[H]
    \centering
    \caption{
    \textbf{Lowest-performing scenarios.} The five scenarios with the lowest
    three-run mean F1, selected before manual failure attribution. ID 63, a
    third fire-related rewrite, is not among them.
    }
    \label{tab:failure_case_attribution}
    \footnotesize
    \setlength{\tabcolsep}{3.5pt}
    \renewcommand{\arraystretch}{1.05}
    \begin{tabular}{
        c
        >{\raggedright\arraybackslash}p{0.13\textwidth}
        >{\raggedright\arraybackslash}p{0.19\textwidth}
        r
        r
        r
        >{\raggedright\arraybackslash}p{0.32\textwidth}}
        \hline
        ID
        & Type / family
        & Scenario query
        & F1 $\uparrow$
        & Macro FPR $\downarrow$
        & SegRec $\uparrow$
        & Observed failure and implication
        \\
        \hline

        70
        & Event / Falling object
        & A forklift load falls.
        & $0.000$
        & $0.000$
        & $0.000$
        &
        The workflow turned the falling-load event into a fire-or-explosion
        query, so no positive detections arose. Planner drift from object
        motion to an unrelated visual state.
        \\

        83
        & State / Spatial duration
        & A person remains within 1 m of the partially open sliding metal
        door on the right side of the image for more than 5 s.
        & $0.000$
        & $0.000$
        & $0.000$
        &
        The workflow asked whether a person was within the door boundary and
        selected Depth, but the evidence never formed a valid alert. Ambiguous
        local geometry and the sustained-evidence requirement jointly suppress
        true alerts.
        \\

        68
        & Event / Collision
        & A vehicle collision occurs.
        & $0.023$
        & $0.000$
        & $0.333$
        &
        The visual condition again emphasized fire or explosion rather than
        vehicle contact. Stable across runs but semantically wrong, motivating
        relation-preserving planning for contact events.
        \\

        71
        & Event / Object state
        & A forklift is overturned.
        & $0.067$
        & $0.000$
        & $0.333$
        &
        The query was plausible (\emph{forklift overturned or collapsed}), but
        positive evidence appeared only in some runs, suggesting an
        object-state recognition failure for unusual vehicle orientation.
        \\

        44
        & Event / Door interaction
        & A person attempts to open a door.
        & $0.073$
        & $0.021$
        & $1.000$
        &
        The workflow reduced an attempted opening to door contact. Every
        segment overlapped a prediction, but frame-level recall was very low
        and alerts were late, showing the cost of a weaker contact predicate.
        \\
        \hline
    \end{tabular}
\end{table}

\begin{figure}[H]
    \centering
    \includegraphics[width=0.8\textwidth]{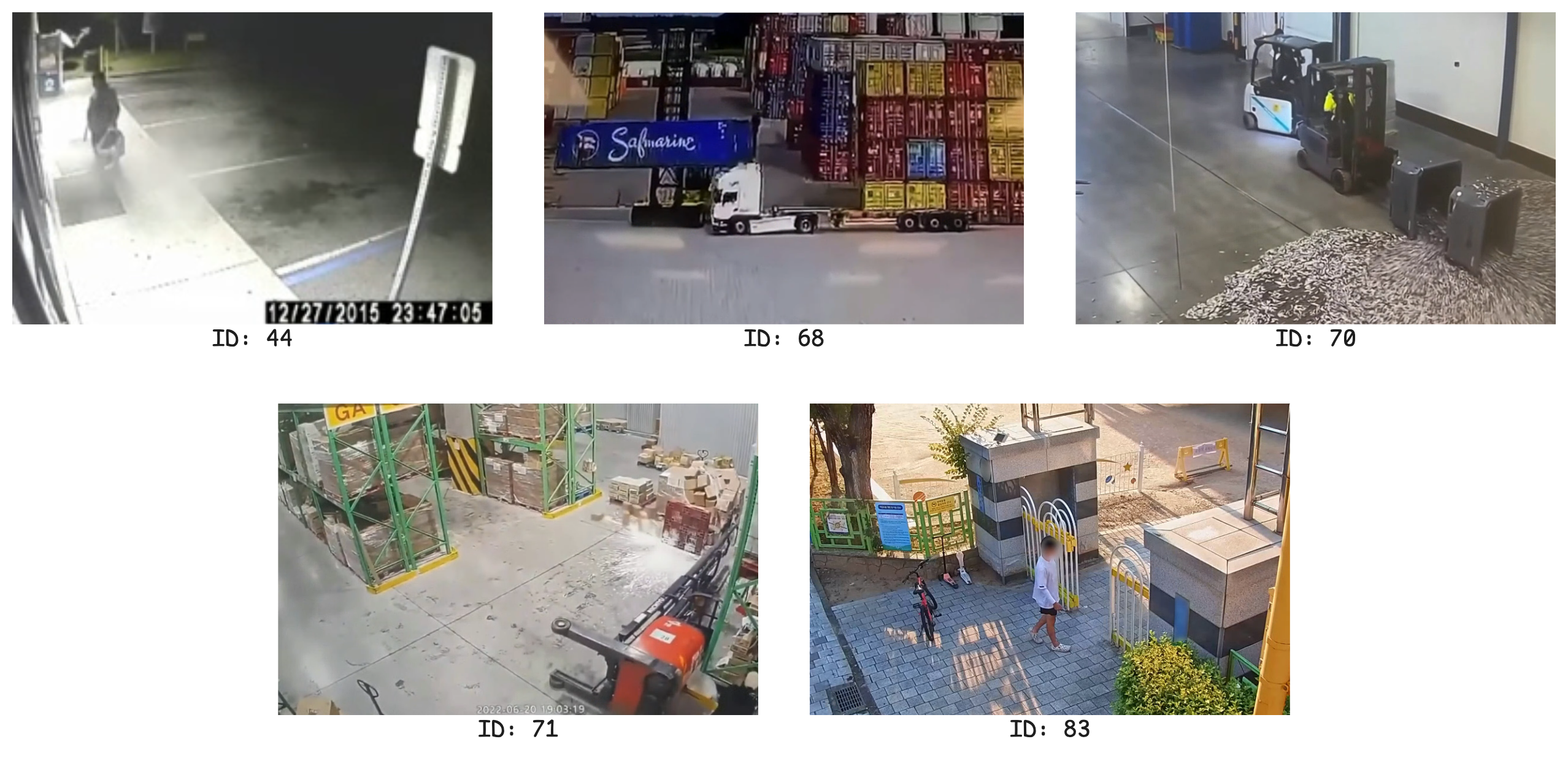}
    \caption{
    \textbf{Representative failure cases.} Frames from the five
    lowest-performing scenarios: planner drift to fire queries (IDs 68 and 70),
    a spatial-duration failure near a sliding door (ID 83), an unusual object
    state (ID 71), and weakened action semantics (ID 44).
    }
    \label{fig:failure_cases}
\end{figure}

\end{document}